%% file: main.tex
\documentclass[journal]{IEEEtran}

\usepackage{cite}
\usepackage{newtxtext}
\usepackage{amsmath,amssymb,amsfonts}
\usepackage{amsthm}

\newtheorem{proposition}{Proposition}
\newtheorem{definition}{Definition}
\newtheorem{lemma}{Lemma}

\usepackage{newtxmath}
\usepackage{dsfont}

\usepackage{tikz}
\usepackage{fontawesome5}
\usetikzlibrary{arrows.meta,positioning,fit,calc,patterns,backgrounds,shapes.geometric}
\usepackage{algorithm}
\usepackage{algpseudocode}
\usepackage{graphicx}
\usepackage{array}
\usepackage{booktabs}
\usepackage{tabularx}
\usepackage{multirow}
\usepackage{threeparttable}
\usepackage{xcolor}
\usepackage{url}

\usepackage{placeins}
\usepackage{needspace}
\usepackage[hidelinks]{hyperref}
\renewcommand{\floatpagefraction}{0.8}

\definecolor{oiblue}{HTML}{0072B2}
\definecolor{oiorange}{HTML}{E69F00}
\definecolor{oigreen}{HTML}{009E73}
\definecolor{oivermil}{HTML}{D55E00}
\definecolor{oiyellow}{HTML}{F0E442}
\newcommand{\okabeito}{\colorlet{blue}{oiblue}\colorlet{orange}{oiorange}%
  \colorlet{green}{oigreen}\colorlet{red}{oivermil}}

\newcommand{\figframe}[1]{{\setlength{\fboxsep}{4pt}\setlength{\fboxrule}{0.5pt}%
\fcolorbox{black!22}{white}{\parbox{\dimexpr\linewidth-2\fboxsep-2\fboxrule\relax}{\centering #1}}}}
\newcommand{\FigBox}[1]{\figframe{#1}}
\input{macros}

\input{macros_design}
\input{macros_lbref}
\input{macros_memetic_five}
\input{macros_memetic_minute}
\input{macros_modelfacts}
\input{macros_prodspec}
\input{macros_release}
\input{macros_rulechange_cost}
\input{macros_secondary}
\input{macros_tii16}
\input{macros_tii2611}
\input{macros_campaign}

\hypersetup{pdfauthor={},
  pdfkeywords={Deep reinforcement learning, flexible job-shop scheduling, machine availability constraints, modular construction, release dates, sequence-dependent setup times, time lags}}

\ExplSyntaxOn
\cs_new:Npn \pact_pad:n #1 { \int_compare:nT { #1 < 100 } { 0 } \int_compare:nT { #1 < 10 } { 0 } \int_eval:n { #1 } }
\NewExpandableDocumentCommand { \grp } { m }
  { \int_compare:nTF { #1 > 999 }
      { \int_div_truncate:nn { #1 } { 1000 } {,} \pact_pad:n { \int_mod:nn { #1 } { 1000 } } }
      { \int_eval:n { #1 } } }
\ExplSyntaxOff

\def\magn#1{\expandafter\pactMagn#1\relax}
\def\pactMagn#1#2\relax{\ifx+#1#2\else\ifx-#1#2\else#1#2\fi\fi}
\usepackage{pdfpages}
\begin{document}

\title{Learning a Unified Policy for Flexible Job-Shop Scheduling With Composable Timing Rules}

\author{Ziheng~Zhang,~\IEEEmembership{Student~Member,~IEEE,}
Wei~Zhang,~\IEEEmembership{Senior~Member,~IEEE,}
Xin~Lou, and~Hao~Zhang%
\thanks{Z.~Zhang, W.~Zhang, and X.~Lou are with the Singapore Institute of
Technology, Singapore. H.~Zhang is with the Harbin Institute of Technology,
Harbin, China (e-mail: ziheng.zhang@singaporetech.edu.sg;
wei.zhang@singaporetech.edu.sg; lou.xin@singaporetech.edu.sg;
zhh1000@hit.edu.cn). \emph{(Corresponding author: Wei~Zhang.)}}%
\thanks{Manuscript submitted December~2026. This work has been submitted to
the IEEE for possible publication. Copyright may be transferred without
notice, after which this version may no longer be accessible.}}
\markboth{Preprint}%
{Zhang \emph{et al.}: Learning a Unified Policy for Flexible Job-Shop Scheduling With Composable Timing Rules}
\newif\iffinal
\finaltrue
\newcommand{\Pending}[1]{\iffinal\errmessage{Pending number: #1}\else\textbf{[#1 pending]}\fi}
\newcommand{\NumWord}[1]{\ifcase#1 zero\or one\or two\or three\or four\or five\or six\or seven\or eight\or nine\else#1\fi}
\newcommand{\SupportSeedsWord}{\NumWord{\SupportSeeds}}
\def\mainWord#1#2{\def\mainA{#2}\edef\mainB{\csname #1\endcsname}%
  \ifx\mainA\mainB\else\errmessage{main: #1 is not #2}\fi}
\ifnum\RccChecksComputed=4 \else\errmessage{main: not four computed checks}\fi
\ifnum\RccChecksDeclared=2 \else\errmessage{main: not two declared checks}\fi
\ifnum\RccChecksOrganizational=1 \else\errmessage{main: not one organizational check}\fi
\ifnum\SxtComboN=\numexpr\SxtTrainN+\SxtHeldN\relax\else\errmessage{main: the training and held-out combinations are not the sixteen}\fi
\ifnum\numexpr\SxtPolSpecTenEquivOneN+\SxtPolSpecTenNonInfOneN+\SxtPolSpecTenInconclOneN+\SxtPolSpecTenInferiorOneN\relax=\SxtComboN\relax\else\errmessage{main: the verdict counts of Table III do not cover the sixteen combinations}\fi
\ifnum\numexpr100*\MminInitPhaseS\relax=\numexpr60*\MemeticInitShare\relax\relax\else\errmessage{main: the first population of a one-minute run is not the stated share}\fi
\ifnum\numexpr100*\MfivInitPhaseS\relax=\numexpr\MfivBudgetS*\MemeticInitShare\relax\relax\else\errmessage{main: the first population of a five-minute run is not the stated share}\fi
\ifnum\MfivBudgetS=\numexpr60*\ReportBudgetMidMin\relax\relax\else\errmessage{main: the five-minute budget is not five minutes}\fi
\ifnum\LbrTenCombLGapMemN=\TimedTrainInst\relax\else\errmessage{main: the memetic gap to the bound is on other instances}\fi\ifnum\LbrTenCombLGapSolverN=\TimedTrainInstSolver\relax\else\errmessage{main: the solver gap to the bound is on other instances}\fi
\ifnum\SecPolHgnnPubSeedN=\SupportSeeds\relax\else\errmessage{main: the published scheduler with its published reward does not have the first three seeds}\fi
\maketitle
\input{s0_abstract}


\section{Introduction}\label{sec:intro}
\input{s1_intro_front}

\section{Related Work}\label{sec:related}
\input{s2_related}

\section{System Model and Problem Statement}\label{sec:family}
\input{s3_knowledge}

\section{The PACT Framework}\label{sec:pact}
\input{s3b_framework}

\input{s4_reward}

\input{s5_system}

\section{Benchmark and Experimental Design}\label{sec:setup}
\input{s6_setup}

\section{Results}\label{sec:results}
\input{s7_results_q1}
\input{s7_results_q2}
\input{s7_results_q3}
\renewcommand{\floatpagefraction}{0.92}
\input{s7_results_q4}
\input{s7_results_q5}

\input{s8_discussion}

\input{s9_conclusion}

\section*{Code and Data Availability}
Code, trained models, result files, the benchmark generator, and the
descriptor records of every test instance are openly available at
\url{https://github.com/NTUZZH/PACT-FJSP}, release tag v1.0.0.
\FloatBarrier
\section*{Acknowledgment}
This research is supported by A*STAR under its MTC Individual Research
Grants (IRG) (Award M23M6c0113), MTC Programmatic (Award M23L9b0052), and the
Shanghai Sci-tech Co-research Program (Award 25HB2702600). During the
preparation of this work the authors used generative language tools to
improve the language and readability of the manuscript. After using these
tools, the authors reviewed and edited the content as needed and take full
responsibility for the content of the publication.

\bibliographystyle{IEEEtran}
\bibliography{refs}

\clearpage
\includepdf[pages=-]{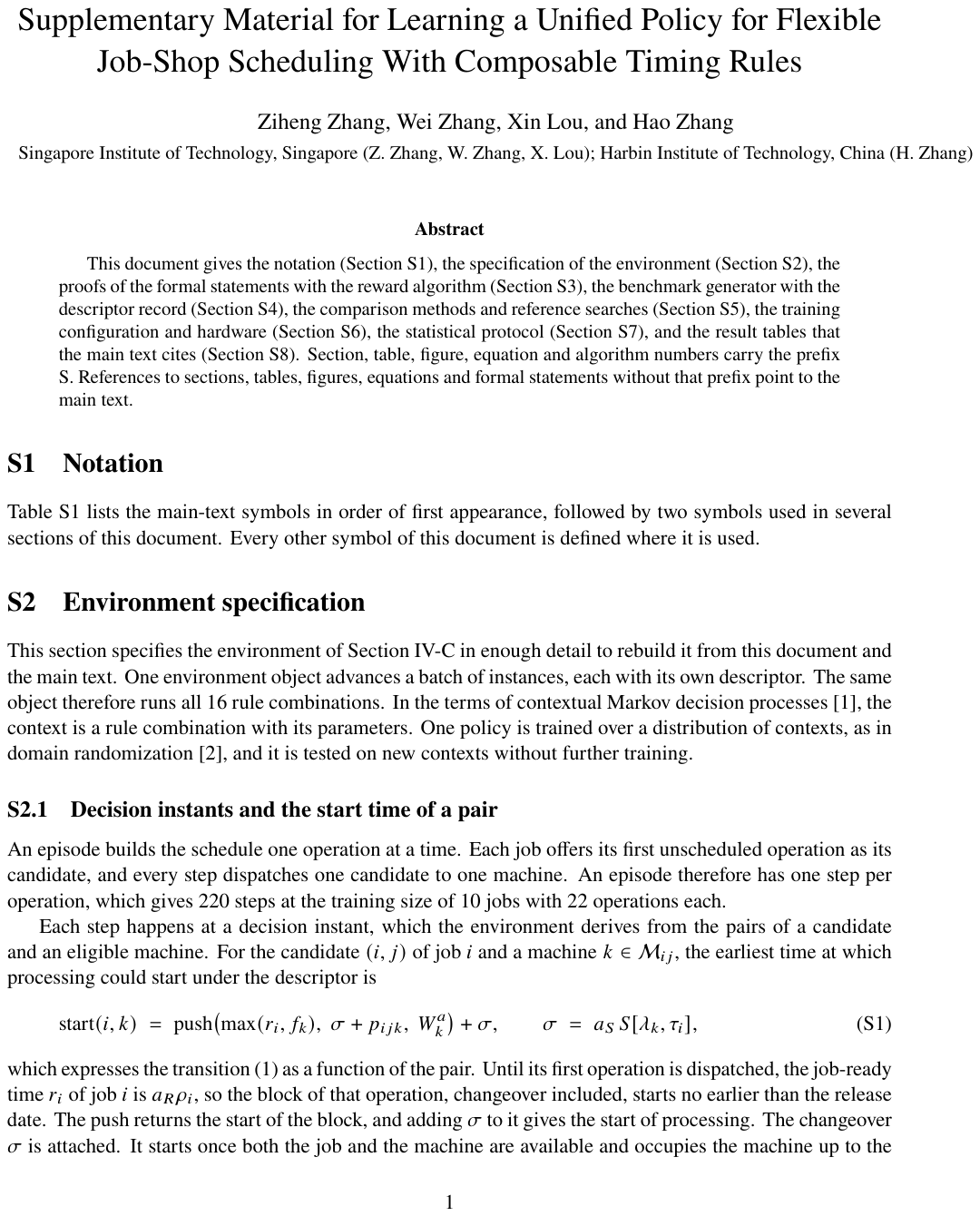}

\end{document}

%% file: macros.tex
\newcommand{\EqMargin}{1}          %

\newcommand{\ModulesPerFloor}{27}    %

%% file: macros_design.tex
\newcommand{\LoadTenJobs}{10}  %

%% file: macros_lbref.tex
\newcommand{\LbrTenCombLGapMemN}{30}  %
\newcommand{\LbrTenCombLGapSolverN}{10}  %

%% file: macros_memetic_five.tex
\newcommand{\MfivBudgetS}{300}  %
\newcommand{\MfivInitPhaseS}{30}  %

%% file: macros_memetic_minute.tex
\newcommand{\MminInitPhaseS}{6}  %

%% file: macros_modelfacts.tex
\newcommand{\OpDurMedian}{4}  %

%% file: macros_prodspec.tex
\newcommand{\PbsFiftyModules}{50}  %
\newcommand{\PbsEightyModules}{80}  %

%% file: macros_release.tex
\newcommand{\RelDrawFrac}{0.25}  %

%% file: macros_rulechange_cost.tex
\newcommand{\RccChecksComputed}{4}  %
\newcommand{\RccChecksDeclared}{2}  %
\newcommand{\RccChecksOrganizational}{1}  %

%% file: macros_secondary.tex
\newcommand{\SecPolHgnnPubSeedN}{3}  %

%% file: macros_tii16.tex
\newcommand{\SxtComboN}{16}  %
\newcommand{\SxtTrainN}{12}  %
\newcommand{\SxtHeldN}{4}  %
\newcommand{\SxtParams}{33042}  %
\newcommand{\SxtParamsNonR}{32786}  %
\newcommand{\SxtPolUpdates}{4000}  %
\newcommand{\SxtSpecUpdates}{1000}  %
\newcommand{\SxtSpecN}{16}  %
\newcommand{\SxtUpdateRatio}{4}  %
\newcommand{\SxtEnvs}{20}  %
\newcommand{\SxtPolEpisodesPerCombo}{6667}  %
\newcommand{\SxtSpecEpisodes}{20000}  %
\newcommand{\SxtPolSeedN}{10}  %
\newcommand{\SxtAdjLevel}{97.5}  %
\newcommand{\SxtSeedN}{5}  %
\newcommand{\SxtPolSpecFiveN}{+0.52}  %
\newcommand{\SxtPolSpecFiveNLo}{-0.12}  %
\newcommand{\SxtPolSpecFiveNHi}{+1.10}  %
\newcommand{\SxtPolSpecFiveNVOne}{inconclusive}  %
\newcommand{\SxtPolSpecFiveL}{+0.14}  %
\newcommand{\SxtPolSpecFiveLLo}{-0.21}  %
\newcommand{\SxtPolSpecFiveLHi}{+0.48}  %
\newcommand{\SxtPolSpecFiveLVOne}{equivalent}  %
\newcommand{\SxtPolSpecFiveS}{0.00}  %
\newcommand{\SxtPolSpecFiveSLo}{-0.42}  %
\newcommand{\SxtPolSpecFiveSHi}{+0.40}  %
\newcommand{\SxtPolSpecFiveSVOne}{equivalent}  %
\newcommand{\SxtPolSpecFiveW}{+0.14}  %
\newcommand{\SxtPolSpecFiveWLo}{-0.92}  %
\newcommand{\SxtPolSpecFiveWHi}{+1.19}  %
\newcommand{\SxtPolSpecFiveWVOne}{inconclusive}  %
\newcommand{\SxtPolSpecFiveR}{+0.02}  %
\newcommand{\SxtPolSpecFiveRLo}{-0.40}  %
\newcommand{\SxtPolSpecFiveRHi}{+0.40}  %
\newcommand{\SxtPolSpecFiveRVOne}{equivalent}  %
\newcommand{\SxtPolSpecFiveLS}{-0.03}  %
\newcommand{\SxtPolSpecFiveLSLo}{-0.33}  %
\newcommand{\SxtPolSpecFiveLSHi}{+0.26}  %
\newcommand{\SxtPolSpecFiveLSVOne}{equivalent}  %
\newcommand{\SxtPolSpecFiveLW}{+0.40}  %
\newcommand{\SxtPolSpecFiveLWLo}{+0.02}  %
\newcommand{\SxtPolSpecFiveLWHi}{+0.77}  %
\newcommand{\SxtPolSpecFiveLWVOne}{equivalent}  %
\newcommand{\SxtPolSpecFiveLR}{-0.40}  %
\newcommand{\SxtPolSpecFiveLRLo}{-0.79}  %
\newcommand{\SxtPolSpecFiveLRHi}{-0.06}  %
\newcommand{\SxtPolSpecFiveLRVOne}{equivalent}  %
\newcommand{\SxtPolSpecFiveSW}{-0.36}  %
\newcommand{\SxtPolSpecFiveSWLo}{-0.95}  %
\newcommand{\SxtPolSpecFiveSWHi}{+0.16}  %
\newcommand{\SxtPolSpecFiveSWVOne}{equivalent}  %
\newcommand{\SxtPolSpecFiveSR}{-0.23}  %
\newcommand{\SxtPolSpecFiveSRLo}{-0.64}  %
\newcommand{\SxtPolSpecFiveSRHi}{+0.16}  %
\newcommand{\SxtPolSpecFiveSRVOne}{equivalent}  %
\newcommand{\SxtPolSpecFiveWR}{+0.09}  %
\newcommand{\SxtPolSpecFiveWRLo}{-0.37}  %
\newcommand{\SxtPolSpecFiveWRHi}{+0.56}  %
\newcommand{\SxtPolSpecFiveWRVOne}{equivalent}  %
\newcommand{\SxtPolSpecFiveLSW}{-0.09}  %
\newcommand{\SxtPolSpecFiveLSWLo}{-0.59}  %
\newcommand{\SxtPolSpecFiveLSWHi}{+0.40}  %
\newcommand{\SxtPolSpecFiveLSWVOne}{equivalent}  %
\newcommand{\SxtPolSpecFiveLSR}{-0.27}  %
\newcommand{\SxtPolSpecFiveLSRLo}{-0.59}  %
\newcommand{\SxtPolSpecFiveLSRHi}{+0.04}  %
\newcommand{\SxtPolSpecFiveLSRVOne}{equivalent}  %
\newcommand{\SxtPolSpecFiveLWR}{-0.61}  %
\newcommand{\SxtPolSpecFiveLWRLo}{-1.22}  %
\newcommand{\SxtPolSpecFiveLWRHi}{-0.05}  %
\newcommand{\SxtPolSpecFiveLWRVOne}{non-inferior only}  %
\newcommand{\SxtPolSpecFiveSWR}{-0.24}  %
\newcommand{\SxtPolSpecFiveSWRLo}{-0.94}  %
\newcommand{\SxtPolSpecFiveSWRHi}{+0.35}  %
\newcommand{\SxtPolSpecFiveSWRVOne}{equivalent}  %
\newcommand{\SxtPolSpecFiveLSWR}{+0.11}  %
\newcommand{\SxtPolSpecFiveLSWRLo}{-0.29}  %
\newcommand{\SxtPolSpecFiveLSWRHi}{+0.50}  %
\newcommand{\SxtPolSpecFiveLSWRVOne}{equivalent}  %
\newcommand{\SxtPolSpecFivePoolAll}{-0.05}  %
\newcommand{\SxtPolSpecFivePoolAllLo}{-0.23}  %
\newcommand{\SxtPolSpecFivePoolAllHi}{+0.12}  %
\newcommand{\SxtPolSpecFivePoolAllVOne}{equivalent}  %
\newcommand{\SxtPolSpecFivePoolTrain}{-0.02}  %
\newcommand{\SxtPolSpecFivePoolTrainLo}{-0.20}  %
\newcommand{\SxtPolSpecFivePoolTrainHi}{+0.16}  %
\newcommand{\SxtPolSpecFivePoolTrainVOne}{equivalent}  %
\newcommand{\SxtPolSpecFivePoolHeld}{-0.14}  %
\newcommand{\SxtPolSpecFivePoolHeldLo}{-0.45}  %
\newcommand{\SxtPolSpecFivePoolHeldHi}{+0.15}  %
\newcommand{\SxtPolSpecFivePoolHeldVOne}{equivalent}  %
\newcommand{\SxtPolSpecFiveInconclOneCombos}{N, W}  %
\newcommand{\SxtPolSpecTenSeedN}{10}  %
\newcommand{\SxtPolSpecTenN}{+0.67}  %
\newcommand{\SxtPolSpecTenNLo}{+0.14}  %
\newcommand{\SxtPolSpecTenNHi}{+1.21}  %
\newcommand{\SxtPolSpecTenNVOne}{inferior}  %
\newcommand{\SxtPolSpecTenL}{+0.10}  %
\newcommand{\SxtPolSpecTenLLo}{-0.22}  %
\newcommand{\SxtPolSpecTenLHi}{+0.39}  %
\newcommand{\SxtPolSpecTenLVOne}{equivalent}  %
\newcommand{\SxtPolSpecTenS}{-0.30}  %
\newcommand{\SxtPolSpecTenSLo}{-0.71}  %
\newcommand{\SxtPolSpecTenSHi}{+0.09}  %
\newcommand{\SxtPolSpecTenSVOne}{equivalent}  %
\newcommand{\SxtPolSpecTenW}{+0.36}  %
\newcommand{\SxtPolSpecTenWLo}{-0.34}  %
\newcommand{\SxtPolSpecTenWHi}{+1.05}  %
\newcommand{\SxtPolSpecTenWVOne}{inconclusive}  %
\newcommand{\SxtPolSpecTenR}{+0.05}  %
\newcommand{\SxtPolSpecTenRLo}{-0.23}  %
\newcommand{\SxtPolSpecTenRHi}{+0.30}  %
\newcommand{\SxtPolSpecTenRVOne}{equivalent}  %
\newcommand{\SxtPolSpecTenLS}{-0.22}  %
\newcommand{\SxtPolSpecTenLSLo}{-0.53}  %
\newcommand{\SxtPolSpecTenLSHi}{+0.06}  %
\newcommand{\SxtPolSpecTenLSVOne}{equivalent}  %
\newcommand{\SxtPolSpecTenLW}{+0.17}  %
\newcommand{\SxtPolSpecTenLWLo}{-0.17}  %
\newcommand{\SxtPolSpecTenLWHi}{+0.51}  %
\newcommand{\SxtPolSpecTenLWVOne}{equivalent}  %
\newcommand{\SxtPolSpecTenLR}{-0.29}  %
\newcommand{\SxtPolSpecTenLRLo}{-0.62}  %
\newcommand{\SxtPolSpecTenLRHi}{-0.02}  %
\newcommand{\SxtPolSpecTenLRVOne}{equivalent}  %
\newcommand{\SxtPolSpecTenSW}{-0.23}  %
\newcommand{\SxtPolSpecTenSWLo}{-0.63}  %
\newcommand{\SxtPolSpecTenSWHi}{+0.14}  %
\newcommand{\SxtPolSpecTenSWVOne}{equivalent}  %
\newcommand{\SxtPolSpecTenSR}{-0.35}  %
\newcommand{\SxtPolSpecTenSRLo}{-0.66}  %
\newcommand{\SxtPolSpecTenSRHi}{-0.03}  %
\newcommand{\SxtPolSpecTenSRVOne}{equivalent}  %
\newcommand{\SxtPolSpecTenWR}{+0.09}  %
\newcommand{\SxtPolSpecTenWRLo}{-0.30}  %
\newcommand{\SxtPolSpecTenWRHi}{+0.48}  %
\newcommand{\SxtPolSpecTenWRVOne}{equivalent}  %
\newcommand{\SxtPolSpecTenLSW}{-0.23}  %
\newcommand{\SxtPolSpecTenLSWLo}{-0.60}  %
\newcommand{\SxtPolSpecTenLSWHi}{+0.11}  %
\newcommand{\SxtPolSpecTenLSWVOne}{equivalent}  %
\newcommand{\SxtPolSpecTenLSR}{-0.32}  %
\newcommand{\SxtPolSpecTenLSRLo}{-0.57}  %
\newcommand{\SxtPolSpecTenLSRHi}{-0.07}  %
\newcommand{\SxtPolSpecTenLSRVOne}{equivalent}  %
\newcommand{\SxtPolSpecTenLWR}{-0.37}  %
\newcommand{\SxtPolSpecTenLWRLo}{-0.81}  %
\newcommand{\SxtPolSpecTenLWRHi}{+0.02}  %
\newcommand{\SxtPolSpecTenLWRVOne}{equivalent}  %
\newcommand{\SxtPolSpecTenSWR}{-0.22}  %
\newcommand{\SxtPolSpecTenSWRLo}{-0.66}  %
\newcommand{\SxtPolSpecTenSWRHi}{+0.20}  %
\newcommand{\SxtPolSpecTenSWRVOne}{equivalent}  %
\newcommand{\SxtPolSpecTenLSWR}{-0.04}  %
\newcommand{\SxtPolSpecTenLSWRLo}{-0.38}  %
\newcommand{\SxtPolSpecTenLSWRHi}{+0.30}  %
\newcommand{\SxtPolSpecTenLSWRVOne}{equivalent}  %
\newcommand{\SxtPolSpecTenPoolAll}{-0.07}  %
\newcommand{\SxtPolSpecTenPoolAllLo}{-0.20}  %
\newcommand{\SxtPolSpecTenPoolAllHi}{+0.05}  %
\newcommand{\SxtPolSpecTenPoolAllVOne}{equivalent}  %
\newcommand{\SxtPolSpecTenPoolTrain}{-0.03}  %
\newcommand{\SxtPolSpecTenPoolTrainLo}{-0.17}  %
\newcommand{\SxtPolSpecTenPoolTrainHi}{+0.10}  %
\newcommand{\SxtPolSpecTenPoolTrainVOne}{equivalent}  %
\newcommand{\SxtPolSpecTenPoolHeld}{-0.18}  %
\newcommand{\SxtPolSpecTenPoolHeldLo}{-0.39}  %
\newcommand{\SxtPolSpecTenPoolHeldHi}{+0.03}  %
\newcommand{\SxtPolSpecTenPoolHeldVOne}{equivalent}  %
\newcommand{\SxtPolSpecTenEquivOneN}{14}  %
\newcommand{\SxtPolSpecTenNonInfOneN}{0}  %
\newcommand{\SxtPolSpecTenInconclOneN}{1}  %
\newcommand{\SxtPolSpecTenInferiorOneN}{1}  %
\newcommand{\SxtPolSpecTenHeldEquivOneN}{4}  %
\newcommand{\SxtPolSpecTenSecEquivOneN}{15}  %
\newcommand{\SxtPolSpecTenSecNotEquivOneCombos}{N}  %
\newcommand{\SxtRuleSevenN}{-1.34}  %
\newcommand{\SxtRuleSevenL}{-1.06}  %
\newcommand{\SxtRuleSevenS}{+0.77}  %
\newcommand{\SxtRuleSevenW}{-1.88}  %
\newcommand{\SxtRuleSevenR}{-0.48}  %
\newcommand{\SxtRuleSevenLS}{-0.37}  %
\newcommand{\SxtRuleSevenLW}{-1.63}  %
\newcommand{\SxtRuleSevenLR}{+0.20}  %
\newcommand{\SxtRuleSevenSW}{+0.18}  %
\newcommand{\SxtRuleSevenSR}{+0.64}  %
\newcommand{\SxtRuleSevenWR}{-0.69}  %
\newcommand{\SxtRuleSevenLSW}{-0.08}  %
\newcommand{\SxtRuleSevenLSR}{+0.59}  %
\newcommand{\SxtRuleSevenLWR}{+0.04}  %
\newcommand{\SxtRuleSevenSWR}{+0.45}  %
\newcommand{\SxtRuleSevenLSWR}{+0.51}  %
\newcommand{\SxtRuleSevenPoolAll}{-0.26}  %
\newcommand{\SxtRuleSevenPoolAllLo}{-0.47}  %
\newcommand{\SxtRuleSevenPoolAllHi}{-0.06}  %
\newcommand{\SxtRuleSevenAheadN}{6}  %
\newcommand{\SxtRuleSevenBehindN}{3}  %
\newcommand{\SxtGapPolN}{8.4}  %
\newcommand{\SxtGapSpecN}{7.5}  %
\newcommand{\SxtGapPolL}{4.1}  %
\newcommand{\SxtGapSpecL}{3.8}  %
\newcommand{\SxtGapPolS}{8.4}  %
\newcommand{\SxtGapSpecS}{8.8}  %
\newcommand{\SxtGapPolW}{10.5}  %
\newcommand{\SxtGapSpecW}{10.2}  %
\newcommand{\SxtGapPolR}{4.5}  %
\newcommand{\SxtGapSpecR}{4.6}  %
\newcommand{\SxtGapPolLS}{6.2}  %
\newcommand{\SxtGapSpecLS}{6.3}  %
\newcommand{\SxtGapPolLW}{5.5}  %
\newcommand{\SxtGapSpecLW}{5.6}  %
\newcommand{\SxtGapPolLR}{1.3}  %
\newcommand{\SxtGapSpecLR}{1.8}  %
\newcommand{\SxtGapPolSW}{9.7}  %
\newcommand{\SxtGapSpecSW}{10.0}  %
\newcommand{\SxtGapPolSR}{6.8}  %
\newcommand{\SxtGapSpecSR}{7.3}  %
\newcommand{\SxtGapPolWR}{6.8}  %
\newcommand{\SxtGapSpecWR}{6.8}  %
\newcommand{\SxtGapPolLSW}{7.8}  %
\newcommand{\SxtGapSpecLSW}{8.1}  %
\newcommand{\SxtGapPolLSR}{6.0}  %
\newcommand{\SxtGapSpecLSR}{6.2}  %
\newcommand{\SxtGapPolLWR}{2.6}  %
\newcommand{\SxtGapSpecLWR}{3.1}  %
\newcommand{\SxtGapPolSWR}{7.1}  %
\newcommand{\SxtGapSpecSWR}{7.6}  %
\newcommand{\SxtGapPolLSWR}{7.1}  %
\newcommand{\SxtGapSpecLSWR}{7.2}  %
\newcommand{\SxtGapSpecSeedNonR}{10}  %
\newcommand{\SxtGapSpecSeedWithR}{10}  %
\newcommand{\SxtGapPolSeedN}{10}  %
\newcommand{\SxtGapPolPoolAll}{6.4}  %
\newcommand{\SxtGapSpecPoolAll}{6.6}  %
\newcommand{\SxtGapPolPoolTrain}{5.9}  %
\newcommand{\SxtGapSpecPoolTrain}{6.0}  %
\newcommand{\SxtGapPolPoolHeld}{7.9}  %
\newcommand{\SxtGapSpecPoolHeld}{8.2}  %
\newcommand{\SxtCrossMax}{+7.32}  %
\newcommand{\SxtCrossMaxLo}{+4.49}  %
\newcommand{\SxtCrossMaxHi}{+11.44}  %
\newcommand{\SxtCrossMaxSpec}{LW}  %
\newcommand{\SxtCrossMaxUnder}{W}  %
\newcommand{\SxtCrossRowsBehindN}{16}  %
\newcommand{\SxtCrossSeedN}{5}  %
\newcommand{\SxtCrossNSpecLagBehindN}{8}  %
\newcommand{\SxtCrossAddRNeitherN}{8}  %
\newcommand{\SxtCrossDropRBehindN}{7}  %
\newcommand{\SxtCrossTopNWN}{22}  %
\newcommand{\SxtCrossTopNWLagN}{16}  %
\newcommand{\SxtSetStoredPairPoolAll}{-0.12}  %
\newcommand{\SxtSetStoredPairPoolAllLo}{-0.31}  %
\newcommand{\SxtSetStoredPairPoolAllHi}{+0.06}  %
\newcommand{\SxtSetStoredPairEquivOneN}{13}  %
\newcommand{\SxtSetStoredPairNotEquivOneCombos}{N, W, LSW}  %
\newcommand{\SxtSetStoredFourPoolAll}{0.00}  %
\newcommand{\SxtSetStoredFourPoolAllLo}{-0.15}  %
\newcommand{\SxtSetStoredFourPoolAllHi}{+0.12}  %
\newcommand{\SxtSetStoredFourEquivOneN}{14}  %
\newcommand{\SxtSetStoredLswrN}{-5.56}  %
\newcommand{\SxtSetStoredLswrNHi}{-3.41}  %
\newcommand{\SxtSetFreshPairPoolAll}{-0.10}  %
\newcommand{\SxtSetFreshPairPoolAllLo}{-0.28}  %
\newcommand{\SxtSetFreshPairPoolAllHi}{+0.07}  %
\newcommand{\SxtSetFreshPairEquivOneN}{15}  %
\newcommand{\SxtSetFreshPairNotEquivOneCombos}{N}  %
\newcommand{\SxtSetFreshFourPoolAll}{-0.03}  %
\newcommand{\SxtSetFreshFourPoolAllLo}{-0.17}  %
\newcommand{\SxtSetFreshFourPoolAllHi}{+0.10}  %
\newcommand{\SxtSetFreshFourEquivOneN}{14}  %
\newcommand{\SxtSetFreshLswrN}{-5.84}  %
\newcommand{\SxtSetFreshLswrNHi}{-3.64}  %
\newcommand{\SxtSetFreshInstN}{100}  %
\newcommand{\SxtPubSeedN}{5}  %
\newcommand{\SxtPubSdTenPolSpecPoolAll}{-0.26}  %
\newcommand{\SxtPubSdTenPolSpecPoolAllLo}{-0.61}  %
\newcommand{\SxtPubSdTenPolSpecPoolAllHi}{+0.11}  %
\newcommand{\SxtBndLbOverBestW}{83.4}  %
\newcommand{\SxtBndLbOverBestLW}{97.0}  %
\newcommand{\SxtLbrTenChainOverBest}{86.6}  %
\newcommand{\SxtLbrEightyChainOverBest}{30.6}  %
\newcommand{\SxtBkTenLbTwoOverBest}{90.2}  %
\newcommand{\SxtBkFiftyLbTwoOverBest}{82.8}  %
\newcommand{\SxtBkEightyLbTwoOverBest}{85.1}  %
\newcommand{\SxtRplyGapTenMemAll}{+4.16}  %
\newcommand{\SxtFiClassN}{23}  %
\newcommand{\SxtFiDescClassN}{16}  %
\newcommand{\SxtFiSchedClassN}{7}  %
\newcommand{\SxtFiReleaseClassN}{6}  %
\newcommand{\SxtFiTrialsPerClass}{500}  %
\newcommand{\SxtFiDescN}{2560}  %
\newcommand{\SxtFiSchedN}{1440}  %
\newcommand{\SxtProdEightyPolSpecPoolAll}{-3.18}  %
\newcommand{\SxtProdEightyPolSpecPoolAllHi}{-1.76}  %
\newcommand{\SxtProdEightyPolRulePoolAll}{-4.01}  %
\newcommand{\SxtProdEightyPolRulePoolAllHi}{-2.30}  %
\newcommand{\SxtSensRelThreeHalvesPolRuleAll}{+0.28}  %
\newcommand{\SxtHgnnSeedN}{5}  %
\newcommand{\SxtHgnnPolPoolAll}{-2.08}  %
\newcommand{\SxtHgnnPolPoolAllLo}{-2.32}  %
\newcommand{\SxtHgnnPolPoolAllHi}{-1.82}  %
\newcommand{\SxtHgnnSeedAgreeN}{5}  %
\newcommand{\SxtCtlTrainN}{5}  %
\newcommand{\SxtCtlEpisodesPerCombo}{16000}  %
\newcommand{\SxtCtlMultiN}{11}  %
\newcommand{\SxtCtlPolN}{-0.83}  %
\newcommand{\SxtCtlPolNLo}{-1.38}  %
\newcommand{\SxtCtlPolNHi}{-0.35}  %
\newcommand{\SxtCtlPolPoolMulti}{-0.14}  %
\newcommand{\SxtCtlPolPoolMultiLo}{-0.27}  %
\newcommand{\SxtCtlPolPoolMultiHi}{-0.01}  %
\newcommand{\SxtCtlPolMultiEquivOneN}{11}  %
\newcommand{\SxtAblSeedN}{3}  %
\newcommand{\SxtAblPolSpecEquivOneN}{11}  %
\newcommand{\SxtAblSparsePolPoolAll}{+2.47}  %
\newcommand{\SxtAblSparsePolPoolAllLo}{+1.56}  %
\newcommand{\SxtAblSparsePolPoolAllHi}{+3.58}  %
\newcommand{\SxtAblSparsePolBehindN}{16}  %
\newcommand{\SxtAblSparseSpecEquivOneN}{0}  %
\newcommand{\SxtAblDzeroPolPoolAll}{-0.06}  %
\newcommand{\SxtAblDzeroPolPoolAllLo}{-0.20}  %
\newcommand{\SxtAblDzeroPolPoolAllHi}{+0.10}  %
\newcommand{\SxtAblDmaxPolPoolAll}{+0.01}  %
\newcommand{\SxtAblDmaxPolPoolAllLo}{-0.14}  %
\newcommand{\SxtAblDmaxPolPoolAllHi}{+0.16}  %
\newcommand{\SxtShareTotalUpdates}{4000}  %
\newcommand{\SxtShareN}{-0.34}  %
\newcommand{\SxtShareNLo}{-0.79}  %
\newcommand{\SxtShareNHi}{+0.09}  %
\newcommand{\SxtSharePoolAll}{-0.63}  %
\newcommand{\SxtSharePoolAllLo}{-0.78}  %
\newcommand{\SxtSharePoolAllHi}{-0.49}  %
\newcommand{\SxtLatPolMedTen}{0.706}  %
\newcommand{\SxtLatPolMedFifty}{6.81}  %
\newcommand{\SxtLatPolMedEighty}{15.0}  %

%% file: macros_tii2611.tex
\newcommand{\RepSDTwoInstN}{100}  %
\newcommand{\RepBrandInstN}{10}  %

%% file: macros_campaign.tex
\newcommand{\TimedTrainInst}{30}  %
\newcommand{\ReportBudgetMidMin}{5}  %
\newcommand{\SupportSeeds}{3}  %
\newcommand{\MemeticInitShare}{10}  %
\newcommand{\TimedTrainInstSolver}{10}  %

%% file: s0_abstract.tex
\ifnum\SxtPolSpecTenHeldEquivOneN=\SxtHeldN\relax\else\errmessage{abstract: not all held-out combinations are equivalent}\fi
\ifdim\SxtProdEightyPolSpecPoolAll pt<0pt\else\errmessage{abstract: at 80 modules the mean difference against the specialists is not negative}\fi
\ifdim\SxtProdEightyPolSpecPoolAllHi pt<0pt\else\errmessage{abstract: at 80 modules the interval against the specialists does not lie below zero}\fi
\ifdim\SxtProdEightyPolRulePoolAll pt<0pt\else\errmessage{abstract: at 80 modules the mean difference against the rule is not negative}\fi
\ifdim\SxtProdEightyPolRulePoolAllHi pt<0pt\else\errmessage{abstract: at 80 modules the interval against the rule does not lie below zero}\fi
\mainWord{SxtProdEightyPolSpecPoolAllDir}{ahead}\mainWord{SxtProdEightyPolRulePoolAllDir}{ahead}%
\def\absVerdictOK#1{\edef\absVerdictA{\csname #1\endcsname}\def\absVerdictE{equivalent}%
  \def\absVerdictN{non-inferior only}\ifx\absVerdictA\absVerdictE\else\ifx\absVerdictA\absVerdictN
  \else\errmessage{abstract: #1 is neither equivalent nor non-inferior}\fi\fi}%
\absVerdictOK{SxtPubSdTenPolSpecPoolAllVOne}\absVerdictOK{SxtPubSdTwentyPolSpecPoolAllVOne}%
\absVerdictOK{SxtPubBrandPolSpecPoolAllVOne}\absVerdictOK{SxtPubEdataPolSpecPoolAllVOne}%
\absVerdictOK{SxtPubRdataPolSpecPoolAllVOne}\absVerdictOK{SxtPubVdataPolSpecPoolAllVOne}%
\begin{abstract}
Deep reinforcement learning (DRL) policies for flexible job-shop scheduling are
typically trained under fixed timing constraints, limiting their reuse when
industrial requirements change. This paper proposes Policy Across Composable
Timing Rules (PACT), a unified framework accommodating four timing constraints:
minimum time lags, attached sequence-dependent setup times, machine
unavailability windows, and job release dates. By exploiting their shared
property of delaying operation starts, PACT uses a constraint descriptor to
configure a common state transition, action mask, and makespan estimator across
all \SxtComboN{} combinations. The estimator is proven to lower-bound the makespan of every feasible
completion of a partial schedule and to be exact at termination, supporting an
aligned undiscounted stepwise reward with action-independent initialization. In
a simulated modular construction factory, a single policy trained on
\SxtTrainN{} combinations achieves makespan equivalence to combination-specific
specialists within a \EqMargin\% margin on \SxtPolSpecTenEquivOneN{} of the
\SxtComboN{} combinations, including all \NumWord{\SxtHeldN} unseen during
training. For \PbsEightyModules-module production batches, its makespans are on
average \magn{\SxtProdEightyPolSpecPoolAll}\% and
\magn{\SxtProdEightyPolRulePoolAll}\% lower than those of the specialists and
the best of four dispatching rules, respectively. A separately trained PACT
policy achieves equivalence or non-inferiority to its specialists in pooled
analyses of six public test sets. These findings demonstrate the potential of a
single reusable policy to accommodate changing industrial timing constraints
within the studied rule types and parameter ranges.
\end{abstract}

%% file: s1_intro_front.tex
\ifdim\SxtCrossMax pt>0pt\else\errmessage{I: the largest cross-evaluation cell is not a longer specialist schedule}\fi
\ifnum\SxtPolSpecTenHeldEquivOneN=\SxtHeldN\relax\else\errmessage{I: not all held-out combinations are equivalent}\fi
\mainWord{SxtCtlTrainCombos}{N, L, S, W, R}%
\ifnum\SxtCtlMultiN=\numexpr\SxtComboN-\SxtCtlTrainN\relax\else\errmessage{I: the control's untrained combinations are not those of two or more rules}\fi
\ifnum\SxtCtlPolMultiEquivOneN=\SxtCtlMultiN\relax\else\errmessage{I: the control is not equivalent to the policy on every combination of two or more rules}\fi
Industrial flexible job shops operate under timing constraints, hereafter
timing rules, that may change with production processes, product
configurations, equipment availability, and material supply. Four
representative constraints are minimum time lags~\cite{bartusch1988scheduling},
sequence-dependent setup times~\cite{allahverdi2015survey}, machine
unavailability windows~\cite{ma2010survey}, and job release
dates~\cite{pinedo2022scheduling}. These constraints arise individually or jointly in various industrial settings,
including leather manufacturing~\cite{frihat2022employee}, automotive injection
molding~\cite{winklehner2022flexible}, and semiconductor
photolithography~\cite{deenen2023photolithography}. Prefabricated prefinished
volumetric construction (PPVC)~\cite{bca2017ppvc} provides a representative
setting in which all four constraints may coexist and is the basis of the
simulated factory considered in this study. Module production may require
waiting periods for concrete curing or paint drying, depend on the
availability of structural and fit-out materials, incur changeovers between
module types, and accommodate planned machine maintenance.

Constructive scheduling policies trained through deep reinforcement learning
(DRL) generate schedules through sequential dispatching decisions, avoiding
iterative instance-specific
search~\cite{zhang2020l2d,song2023fjsp,wang2024daniel}. However, many existing
approaches define their state transitions, action masks, and reward functions
for fixed constraint
configurations~\cite{zhang2020l2d,wang2024daniel,ppvcfjsp2026,farahani2023rgat,valet2022oppmaint},
limiting their adaptability to changes in industrial timing requirements. Four independently activated constraint types yield \SxtComboN{} possible
configurations, each potentially requiring a separate specialist policy.
Reusing specialists across configurations can increase makespan by up to
$\magn{\SxtCrossMax}\%$ in our experiments (Section~\ref{sec:res-e2}).

Conventional approaches, including constraint
programming~\cite{perron2024cpsat}, mixed-integer
programming~\cite{zhao2025milp}, and
metaheuristics~\cite{boyer2021generalized,li2016hybrid}, can accommodate
multiple timing constraints but generally require instance-specific
optimization. Priority dispatching rules~\cite{haupt1989priority} offer a
computationally simpler alternative, although their performance depends on
instance characteristics. Recent studies have explored unified learning-based
models for multiple problem variants in vehicle
routing~\cite{liu2024crossproblem,zhou2024mvmoe}. Concurrent
research has extended this direction to variants of the flexible job-shop
scheduling problem (FJSP) with diverse constraints, although minimum time lags
are not included in the reported constraint set~\cite{choi2026schedformer}. A
complementary question is whether the shared mathematical properties of timing
constraints can support a common scheduling environment and a theoretically
valid makespan estimator, enabling a single policy to retain competitive performance across constraint
combinations.

For constructive scheduling policies, defining the reward as the successive
reduction in a makespan estimate aligns the undiscounted return with the
makespan objective, provided that the initial estimate is action-independent
and the terminal estimate equals the realized makespan~\cite{ng1999policy}. If
the estimate additionally does not exceed the makespan of any feasible
completion of a partial schedule, it provides a valid lower bound for
assessing schedule quality. Prior research has established the admissibility
of a job-chain makespan estimator for flexible job-shop scheduling with
minimum time lags in PPVC production~\cite{ppvcfjsp2026}. Extending this
guarantee to combinations involving attached setup times, machine
unavailability windows, and release dates requires accounting for both
job-side and machine-side timing delays.

The proposed framework is motivated by a shared property of the four timing
constraints: each delays the start of an operation under the adopted
scheduling assumptions. Minimum time lags and release dates postpone job
readiness, whereas attached setups and unavailability windows delay processing
on the assigned machine. This shared structure enables the \SxtComboN{}
constraint combinations to be represented as configurations of a unified
scheduling formulation. Accordingly, this paper proposes Policy Across
Composable Timing Rules (PACT), which represents active constraints and their
parameters through a constraint descriptor that configures a shared state
transition, action mask, and stepwise reward. PACT builds on the lag-aware scheduling environment of Zhang
et al.~\cite{ppvcfjsp2026} and the dual-attention network of Wang
et al.~\cite{wang2024daniel}.  The formulation excludes blocking, maximum time lags, and no-wait
constraints (Section~\ref{sec:family-outside}). New constraint types require
additional implementation and training, whereas changes within the studied
constraint types and parameter ranges can be handled by descriptor
reconfiguration without retraining the existing policy.

The main contributions of this study are threefold:
\begin{enumerate}
\item A composable formulation is developed for minimum time lags, attached
  sequence-dependent setups, machine unavailability windows, and job release
  dates based on their shared property of delaying operation starts
  (Definition~\ref{def:family}). A constraint descriptor enables a common state
  transition and action mask to accommodate all \SxtComboN{} constraint
  combinations.
\item A job-chain makespan estimator incorporating a minimum-setup term is
  proven to lower-bound the makespan of every feasible completion of a partial
  schedule and to be exact at termination under all \SxtComboN{} combinations
  (Proposition~\ref{thm:uniform}). Admissibility provides a valid lower bound
  for assessing schedule quality, while terminal exactness and
  action-independent initialization align the undiscounted stepwise reward
  with the makespan objective.
\item Extensive experiments evaluate whether a single policy can retain the
  scheduling performance of combination-specific specialists. On the simulated
  factory benchmark, PACT achieves makespan equivalence within a \EqMargin\%
  margin on \SxtPolSpecTenEquivOneN{} of the \SxtComboN{} combinations,
  including all \NumWord{\SxtHeldN} unseen during training. A control policy
  trained without joint constraint exposure also achieves equivalence to PACT
  on all \SxtCtlMultiN{} multi-constraint combinations. The framework further
  incorporates configuration checks and an independently implemented schedule
  validator to support deployment.
\end{enumerate}

%% file: s2_related.tex
\subsection{Classical Methods for Timing Constraints}\label{sec:rel-classical}
Exact methods and metaheuristics have treated the four timing rules mostly as
separate FJSP variants. Shen et al.\ apply tabu search to sequence-dependent
setup times~\cite{shen2018solving}, and a mixed-integer model
addresses preventive maintenance~\cite{zhao2025milp}. Greedy
randomized adaptive search with variable neighborhoods handles
minimum time lags~\cite{aallaoui2026graspxvns}, and gene expression
programming constructs reactive scheduling policies for a dynamic FJSP with
job release dates~\cite{nie2013gep}. These models, moves, and rules are
designed for one variant, so a plant that adds a rule
type must adapt them. Constraint programming separates the model from the
solver: one model covers several resource constraints of the
FJSP~\cite{kasapidis2025unified}, and CP-SAT accepts any combination of the
four rules once they are stated~\cite{perron2024cpsat}. However, constraint
programming and metaheuristics search every instance anew, and search effort
grows with shop size. For a generalized FJSP with time lags and
sequence-dependent setups, a greedy randomized adaptive search improves on constraint
programming on instances with more than 100 jobs~\cite{boyer2021generalized}.
In contrast, priority dispatching rules~\cite{haupt1989priority} construct a
schedule directly. Schedule quality depends on the instance and the rule. A
plant that revises its rules thus either runs a search on every instance or
accepts a schedule quality that varies across instances.

\subsection{Learned Schedulers and Models Across Problem Variants}\label{sec:rel-drl}\label{sec:rel-onemodel}
Constructive schedulers trained by DRL build a schedule one assignment at a
time, rival strong heuristics on the job shop and the
FJSP~\cite{zhang2020l2d,song2023fjsp,wang2024daniel}, and transfer without
retraining to new instance sizes~\cite{song2023fjsp}. Later
studies extend them to single constraints, such as sequence-dependent
setups~\cite{farahani2023rgat}, machine availability and
maintenance~\cite{valet2022oppmaint}, the minimum time lags of PPVC
production~\cite{ppvcfjsp2026}, and transport by a scarce vehicle fleet,
where waits depend on the schedule~\cite{bolt2026}. Dynamic schedulers treat
new jobs as random arrivals whose data become known only on
arrival~\cite{lei2024largescale}, whereas the release date of a planned job
is known in advance. Each of these studies fixes its constraints in the
environment and the reward, so a rule change
leaves the plant with a model trained for another problem.

In vehicle routing, models trained across constraint variants solve unseen
combinations of their
constraints~\cite{liu2024crossproblem,zhou2024mvmoe}, rewarded by
the negative tour length at the end of an episode. For the FJSP,
a concurrent study proposes a unified model for variants with diverse
constraints~\cite{choi2026schedformer}. Its state representation turns
constraint types into one feature format and encodes
operation-machine relations in four graphs processed by graph-specific
Transformer blocks. Its experiments cover 16 FJSP variants, listed in its
public repository as all subsets of release dates, sequence-dependent setups,
machine maintenance, and transportation times. The model transfers to unseen
variants, sizes, and distributions without retraining. Like the
routing models, it places the variants in a new network architecture with a
unified input. This paper asks instead whether timing rules that each only
delay a start fit one environment with a proved lower bound, and whether one policy trained there matches the specialists on their
combinations. In
a plant, a model for several combinations has two further requirements: a
reward aligned with the makespan under every combination, and a check of each revised configuration before the model uses it.

\subsection{Per-Step Reward and Research Gap}\label{sec:rel-shaping}\label{sec:rel-prior}\label{sec:rel-gap}\label{sec:rel-knowledge}\label{sec:rel-llm}\label{sec:rel-deploy}
Most constructive schedulers reward each dispatch by the decrease of a
makespan estimate~\cite{zhang2020l2d,song2023fjsp,wang2024daniel,ppvcfjsp2026},
which aligns the return with the makespan under the endpoint conditions of
potential-based shaping~\cite{ng1999policy}. Zhang et al.\ and Wang et al.\
state that their job-chain estimate is a lower bound for the classical job shop
and FJSP~\cite{zhang2020l2d,wang2024daniel}. In contrast, the estimate of
Song et al.\ uses mean processing times and is not a lower
bound~\cite{song2023fjsp}, and Farahani et al.\ reward the makespan
difference between consecutive states without a
bound~\cite{farahani2023rgat}. A later study by Zhang et al.\ proves the bound for
minimum time lags alone~\cite{ppvcfjsp2026}. A setup, however, lengthens the time an
operation occupies its machine, and a window moves its start, so the lag
proof does not carry over directly to these machine-side rules. The second
requirement arises in deployment: before a learned dispatching policy is
released into production, its inputs and schedules require validation, which
reviews of industrial deployments treat as engineering work separate from
training~\cite{stockermann2025rldispatching}.

Among the prior studies of Table~\ref{tab:positioning}, a lower bound under a timing rule is proved for minimum time lags alone~\cite{ppvcfjsp2026}, and only the model of Choi et al.~\cite{choi2026schedformer} serves several combinations; its variants exclude minimum time lags, and no such bound is reported in the available materials. Within these studies, it remains untested whether one policy can
schedule every combination of the four rules, including unseen ones, as well
as a specialist trained for each.
\input{t_positioning}

%% file: t_positioning.tex
\begin{table*}[!t]
\centering
\caption{Learned constructive methods closest to PACT. Check marks denote
properties present in each study, and dashes denote their absence. The last
column shows whether the study proves or only states the lower bound.}
\label{tab:positioning}
\footnotesize
\setlength{\tabcolsep}{3pt}
\begin{tabular*}{\linewidth}{@{\extracolsep{\fill}}l l c c c c c c c l@{}}
\toprule
 & & & & & & one policy & unseen & reward from & \\
 & & \multicolumn{4}{c}{timing rules} & for several & combination & a makespan & lower \\
\cmidrule(lr){3-6}
study & problem & LAG & SETUP & WINDOW & RELEASE & combinations & tested & estimate & bound \\
\midrule
Zhang et al.~\cite{zhang2020l2d} & job shop & -- & -- & -- & -- & -- & -- & \checkmark & stated \\
Song et al.~\cite{song2023fjsp} & FJSP & -- & -- & -- & -- & -- & -- & \checkmark & -- \\
Wang et al.~\cite{wang2024daniel} & FJSP & -- & -- & -- & -- & -- & -- & \checkmark & stated \\
Farahani et al.~\cite{farahani2023rgat} & FJSP & -- & \checkmark & -- & -- & -- & -- & \checkmark & -- \\
Zhang et al.~\cite{ppvcfjsp2026} & FJSP & \checkmark & -- & -- & -- & -- & -- & \checkmark & proved \\
Studies~\cite{liu2024crossproblem,zhou2024mvmoe}
  & routing & -- & -- & -- & -- & \checkmark & \checkmark & -- & -- \\
Choi et al.~\cite{choi2026schedformer} & FJSP & -- & \checkmark & \checkmark & \checkmark & \checkmark & \checkmark & n.r. & n.r. \\
\midrule
PACT (this paper) & FJSP & \checkmark & \checkmark & \checkmark & \checkmark & \checkmark & \checkmark & \checkmark & proved \\
\bottomrule
\end{tabular*}

\vspace{2pt}
\parbox{\linewidth}{\footnotesize The two routing studies combine customer time
windows, open routes, backhauls, and duration limits. The row of Choi et al.\ rests
on the abstract and the public repository of the study, whose machine maintenance is
entered under WINDOW, and n.r.\ marks a property that these sources do not report.}
\end{table*}

%% file: s3_knowledge.tex
\subsection{Flexible Job Shop Under Four Timing Rules}\label{sec:family-base}\label{sec:family-semantics}\label{sec:family-membership}\label{sec:family-outside}
An instance $I$ of the FJSP consists of jobs $i \in \mathcal{J}$, which are
modules in the factory benchmark. Each job is a chain of operations
$(i,1),\dots,(i,n_i)$, and operation $(i,j)$ may run on any machine
$k \in \mathcal{M}_{ij}$ with processing time $p_{ijk} > 0$, subject to job
precedence and one operation per machine at a time. Jobs wait between operations in
unlimited buffers, and the objective is the makespan $C_{\max}$.

The plant imposes four timing rules (Fig.~\ref{fig:hooks}), and the
activation bits $a_L, a_S, a_W, a_R \in \{0,1\}$ select the
rule combination.
\begin{itemize}
\item \textbf{LAG}. A minimum time lag~\cite{bartusch1988scheduling}
  $\ell_{ij} \ge 0$ makes the successor of $(i,j)$ ready only at
  $C_{ij} + \ell_{ij}$, and the machine is free during the lag.
\item \textbf{SETUP}. A sequence-dependent setup~\cite{allahverdi2015survey}
  is a changeover $S[\tau,\tau']$ that a machine incurs when it switches from
  a job of setup class $\tau$ to a job of class $\tau'$. Each job $i$ carries
  the setup class $\tau_i \in \{1,\dots,K\}$ of its product route, and a
  machine that has yet to process a job starts in state $\iota$, so its first
  job incurs the cold-start setup $S[\iota,\tau']$. Setups are assumed
  \emph{attached}: a changeover starts only when its job is at the machine,
  and $S$ holds only the part of a changeover that needs the job there.
\item \textbf{WINDOW}. Under a machine unavailability
  window~\cite{ma2010survey}, machine $k$ is out of service on a finite union
  of disjoint half-open intervals $W_k = \bigcup_m [s_m, e_m)$. The changeover
  and the processing of an operation form one block, and a block that would
  overlap a window starts after it, as in non-resumable availability
  constraints.
\item \textbf{RELEASE}. A release date~\cite{pinedo2022scheduling} $\rho_i \ge 0$ makes the first
  operation of job $i$ ready only at $\rho_i$, so neither its changeover nor
  its processing starts earlier.
\end{itemize}

A lag and a release date both make a job wait without occupying a machine.
However, a lag is internal to the job: it is set by a process step, such as
concrete curing in a PPVC module, runs from the completion of the predecessor, and
moves whenever that completion moves. A release date is external to the
routing: it precedes the first operation and is fixed outside the shop by the
delivery of the steel frame or fit-out material, a design approval, or an
upstream production step, so no decision in the shop moves it. The makespan
estimate therefore adds the release date at the head of each job chain and
time lags between consecutive operations.
\input{fig_hooks}

The function $\mathrm{push}(t, d, W) = \min\{t' \ge t : [t', t'+d) \cap W =
\emptyset\}$ returns the earliest start at or after $t$ of a block of length
$d$ that avoids the set $W$. On machine $k$, this set is $W_k^{a}$, which
equals $W_k$ if $a_W = 1$ and $\emptyset$ otherwise. Scheduling $(i,j)$ on
machine $k$ then follows one transition under every rule combination and
parameter value,
\begin{align}
\sigma &= a_S \, S[\lambda_k, \tau_i], \qquad
b = \max(r_i, f_k), \nonumber\\
b' &= \mathrm{push}\bigl(b,\; \sigma + p_{ijk},\; W_k^{a}\bigr), \qquad
C_{ij} = b' + \sigma + p_{ijk}, \nonumber\\
r_i &\leftarrow C_{ij} + a_L \ell_{ij}, \qquad
f_k \leftarrow C_{ij}, \qquad \lambda_k \leftarrow \tau_i,
\label{eq:dynamics}
\end{align}
where $r_i$, $f_k$, and $\lambda_k$ are the job-ready time, the
machine-free time, and the machine's last processed class, with initial
values $r_i = a_R\rho_i$, $f_k = 0$, and $\lambda_k = \iota$.

In Eq.~\eqref{eq:dynamics}, each rule only delays an operation's start, through the job or the machine, as Definition~\ref{def:family} makes precise.
\begin{definition}[Rules that only delay a start]\label{def:family}
A timing rule only delays a start if its sole effect on the
transition~\eqref{eq:dynamics} is one or both of the following.
\begin{enumerate}
\item[(i)] The rule adds a job-side delay $\delta_{\mathrm{job}}(i,j) \ge 0$
  that does not depend on the schedule, so the successor of $(i,j)$ becomes
  ready $\delta_{\mathrm{job}}(i,j)$ after $C_{ij}$. With $C_{i,0} := 0$, the
  delay $\delta_{\mathrm{job}}(i,0)$ is the ready time of the first operation
  of job $i$.
\item[(ii)] The rule applies a machine-side start map $\varphi_{ijk}$
  between the earliest block start $b=\max(r_i,f_k)$ of $(i,j)$ on machine
  $k$ and its processing start. The map takes a time and returns a time. It is
  inflationary ($t \le \varphi_{ijk}(t)$), monotone
  ($t \le t' \Rightarrow \varphi_{ijk}(t) \le \varphi_{ijk}(t')$), and
  computable from the descriptor and the current partial schedule.
\end{enumerate}
\end{definition}

LAG meets condition~(i) with $\delta_{\mathrm{job}}(i,j)=\ell_{ij}$ and RELEASE
with $\delta_{\mathrm{job}}(i,0)=\rho_i$, whereas SETUP and WINDOW together meet
condition~(ii). For a fixed sequence of dispatches and machine assignments,
activating or enlarging a lag, an attached setup, a window, or a release date
can therefore only delay completion (Supplementary
Remark~S2). Blocking, maximum time lags, and no-wait
constraints fall outside the definition, because each of them bounds a start
from above or couples the starts of two operations.

\subsection{Constraint Descriptor}\label{sec:family-descriptor}
The constraint descriptor $c = (A, \ell, S, W, \rho)$ is a configuration record
of the activation bits $A = (a_L, a_S, a_W, a_R)$ and the parameters $\ell$,
$S$, $W$, and $\rho$. Each of the \SxtComboN{} combinations is named by its
active rules: $N$ (none), $L$, $S$, $W$, $R$, $LS$, $LW$, $LR$, $SW$, $SR$,
$WR$, $LSW$, $LSR$, $LWR$, $SWR$, and $LSWR$. The set
$\mathfrak{F}_{\mathrm{LSWR}}$ contains every descriptor with nonnegative lags,
setups, and release dates and with windows as defined above. Every rule of
such a descriptor meets Definition~\ref{def:family}, and the formal claims
below are stated for this set. A rule change is thus a
revision of this record (Supplementary Section~S4.5).

\subsection{Decision Process and Problem Statement}\label{sec:family-problem}\label{sec:theory-alignment}
Scheduling $I$ under $c \in \mathfrak{F}_{\mathrm{LSWR}}$ is a finite Markov
decision process whose state $s_t$ is the partial schedule after $t$ dispatch
decisions and whose episode ends at the complete schedule $s_T$. Each action
$a_t$ assigns one operation to one eligible machine at a decision instant,
which is the earliest time at which the next operation of any job can start
processing. The \emph{non-delay mask} admits only the legal operation-machine
pairs whose processing can start at this instant after any setup. As with any
non-delay class, it may exclude every optimal schedule. When
the best schedules of the memetic algorithm at the training size are rebuilt
under this mask, they become longer on average by $\magn{\SxtRplyGapTenMemAll}\%$
(Supplementary Section~S2.3). The public benchmark uses an active mask, which also
lets a machine wait for a later job and is, with setups, likewise a heuristic
restriction. Each benchmark uses one mask for all \SxtComboN{} combinations,
and neither mask changes the transition or the estimate.

A constructive policy learns from a reward after every dispatch,
$R_t = \hat C(s_t;c) - \hat C(s_{t+1};c)$, where $\hat C(s;c)$ estimates the
final makespan from the partial schedule. If the initial value
$\hat C(s_0;c)$ does not depend on the actions and the terminal value equals
the makespan, $\hat C(s_T;c) = C_{\max}(s_T)$, the rewards of an episode sum
to
\begin{equation}
\sum_{t=0}^{T-1} R_t = \hat C(s_0;c) - C_{\max}(s_T),
\label{eq:return}
\end{equation}
so maximizing the undiscounted return minimizes the makespan. This
potential-based shaping identity~\cite{ng1999policy} holds for any estimate
that meets the two endpoint conditions, and an estimate that never exceeds
the makespan of any feasible completion is, in addition, a lower bound. The
problem addressed in this paper is thus to find a transition, a mask, and an
estimate that meet both conditions under every descriptor in
$\mathfrak{F}_{\mathrm{LSWR}}$, and to train one policy on them that matches every specialist.

%% file: fig_hooks.tex
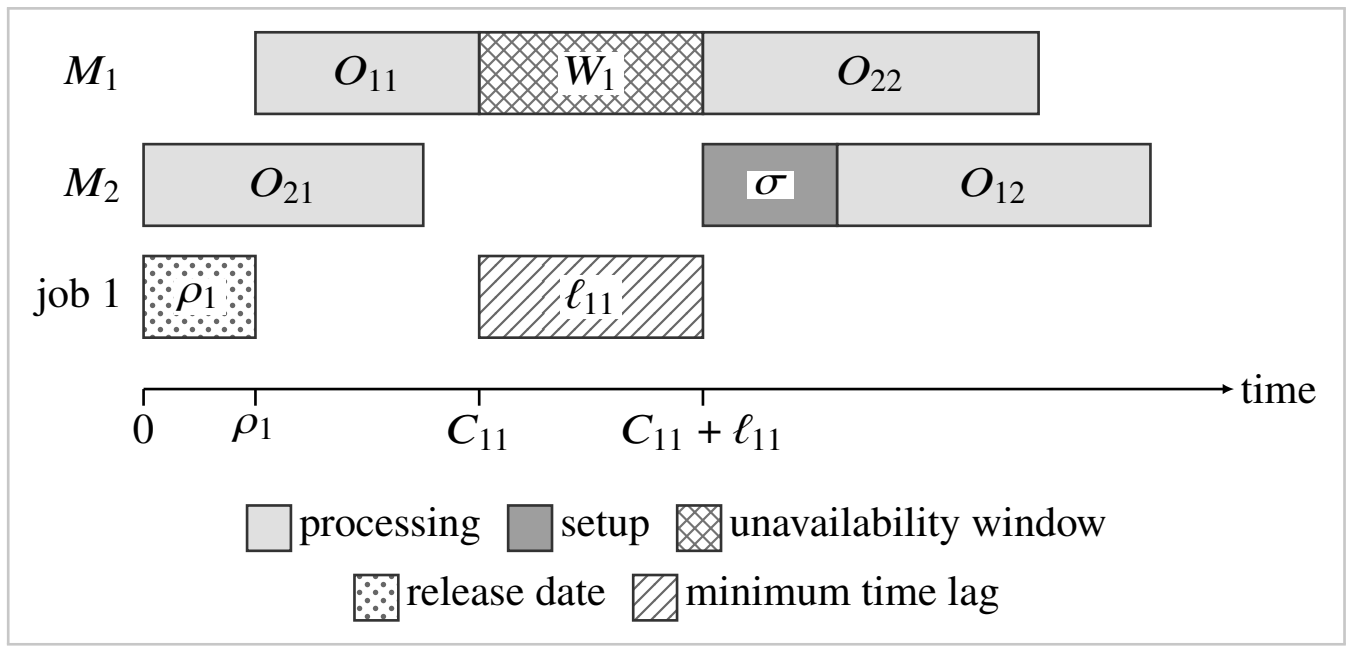
\begin{figure}[!t]
\centering
\figframe{%
\begin{tikzpicture}[x=7.4mm, y=1mm, font=\fontsize{8}{9.6}\selectfont,
  every node/.style={text=black, inner sep=0pt},
  proc/.style={draw=black!80, line width=0.5pt, fill=black!12},
  setp/.style={draw=black!80, line width=0.5pt, fill=black!38},
  lagb/.style={draw=black!80, line width=0.5pt, pattern=north east lines, pattern color=black!60},
  winb/.style={draw=black!80, line width=0.5pt, pattern=crosshatch, pattern color=black!55},
  relb/.style={draw=black!80, line width=0.5pt, pattern=crosshatch dots, pattern color=black!60},
  lbl/.style={fill=white, inner sep=0.8pt},
  rowlab/.style={anchor=east},
  axis/.style={-{Latex[length=2.2pt,width=2pt]}, line width=0.5pt},
  tick/.style={line width=0.5pt}]
\def\bh{5.4}   %
\def\yA{14.0}  %
\def\yB{6.6}   %
\def\yJ{-0.8}  %
\filldraw[proc] (1,\yA) rectangle (3,\yA+\bh);   \node at (2,\yA+\bh/2) {$O_{11}$};
\filldraw[winb] (3,\yA) rectangle (5,\yA+\bh);   \node[lbl] at (4,\yA+\bh/2) {$W_{1}$};
\filldraw[proc] (5,\yA) rectangle (8,\yA+\bh);   \node at (6.5,\yA+\bh/2) {$O_{22}$};
\filldraw[proc] (0,\yB) rectangle (2.5,\yB+\bh); \node at (1.25,\yB+\bh/2) {$O_{21}$};
\filldraw[setp] (5,\yB) rectangle (6.2,\yB+\bh); \node[lbl] at (5.6,\yB+\bh/2) {$\sigma$};
\filldraw[proc] (6.2,\yB) rectangle (9,\yB+\bh); \node at (7.6,\yB+\bh/2) {$O_{12}$};
\filldraw[relb] (0,\yJ) rectangle (1,\yJ+\bh);   \node[lbl] at (0.5,\yJ+\bh/2) {$\rho_{1}$};
\filldraw[lagb] (3,\yJ) rectangle (5,\yJ+\bh);   \node[lbl] at (4,\yJ+\bh/2) {$\ell_{11}$};
\node[rowlab] at (-0.18,\yA+\bh/2) {$M_1$};
\node[rowlab] at (-0.18,\yB+\bh/2) {$M_2$};
\node[rowlab] at (-0.18,\yJ+\bh/2) {job 1};
\def\yX{-4.2}
\draw[axis] (0,\yX) -- (9.75,\yX) node[anchor=west, xshift=1pt] {time};
\foreach \t/\s in {1/{$\rho_{1}$}, 3/{$C_{11}$}, 5/{$C_{11}+\ell_{11}$}}{
  \draw[tick] (\t,\yX) -- (\t,\yX-1.1);
  \node[anchor=north] at (\t,\yX-1.6) {\s};}
\draw[tick] (0,\yX) -- (0,\yX-1.1);
\node[anchor=north] at (0,\yX-1.6) {$0$};
\coordinate (hkMid) at (current bounding box.center);
\newcommand{\hkSw}[1]{\tikz[baseline=-0.6mm]\filldraw[#1] (0,-1.6mm) rectangle (2.9mm,1.4mm);}
\node[anchor=center] at (hkMid |- 0,-13.4) {\hkSw{proc}\,processing\hspace{1.7mm}%
  \hkSw{setp}\,setup\hspace{1.7mm}\hkSw{winb}\,unavailability window};
\node[anchor=center] at (hkMid |- 0,-18.0) {\hkSw{relb}\,release date\hspace{1.7mm}%
  \hkSw{lagb}\,minimum time lag};
\end{tikzpicture}}
\caption{The four timing rules on one schedule of two jobs on two machines. The
release date $\rho_1$ and the minimum time lag $\ell_{11}$ hold job~1 before and
after $O_{11}$ without occupying a machine, the setup $\sigma$ on $M_2$ starts when job~1 becomes ready at
$C_{11}+\ell_{11}$, and the window $W_1$ delays $O_{22}$ until it ends.}
\label{fig:hooks}
\end{figure}

%% file: s3b_framework.tex
\subsection{Overview}\label{sec:pact-overview}
PACT keeps the network of a published scheduler and moves every part of
training that depends on the active rules into one environment that reads the
constraint descriptor (Fig.~\ref{fig:overview}). Given a descriptor populated
from plant records, the environment applies the transition~\eqref{eq:dynamics},
builds the state and mask, and computes the reward from the makespan
estimate, while one policy reads the state and mask and returns the next action. Because none
of these parts is written for a particular combination, the same policy parameters are used across all \SxtComboN{} combinations. A rule type outside the four must first be coded in the environment and
validator. This implementation builds on
the released lag-aware environment, backbone settings, and instances of Zhang et al.~\cite{ppvcfjsp2026}. It adds setups, windows, release dates, and the minimum-setup term.
\input{fig_overview}

%% file: fig_overview.tex
\begin{figure*}[!t]
\centering
\definecolor{pactTeal}{HTML}{D3ECEC}%
\definecolor{pactTealLine}{HTML}{2E8B8B}%
\newcommand{\xFttl}{\fontsize{8}{9}\selectfont}%
\newcommand{\xFbdy}{\fontsize{8}{9.4}\selectfont}%
\newcommand{\xFsm}{\fontsize{8}{9.4}\selectfont}%
\newcommand{\xFcell}{\fontsize{7}{8}\selectfont}%
\newcommand{\tierrule}[1]{\textcolor{black!30}{\rule{#1}{0.3pt}}}%
\newcommand{\tier}[1]{\\[-4.4pt]\tierrule{#1}\\[-1.4pt]}%
\def\awd{31.4mm}%
\def\bwd{42.4mm}%
\def\cwd{44.2mm}%
\def\dwd{22.0mm}%
\def\gab{5mm}%
\def\gbc{3.2mm}%
\def\gcd{12mm}%
\def\bpad{2.5mm}%
\def\bpadx{2.2mm}%
\def\rowgap{3.6mm}%
\def\recgap{1.8mm}%
\def\cellgx{0.8mm}%
\def\cellgy{1.1mm}%
\def\cellh{4.2mm}%
\tikzset{
  bx/.style     = {draw, rounded corners=1pt, align=center, line width=0.5pt,
                   inner sep=2pt},
  src/.style    = {bx,  fill=white,       draw=black!80},
  cfg/.style    = {bx,  fill=pactTeal,    draw=black!80},
  mech/.style   = {bx,  fill=pactTeal,    draw=black!80},
  cert/.style   = {bx,  fill=pactTeal,    draw=black!80},
  pol/.style    = {bx,  fill=white,       draw=black!80},
  outc/.style   = {bx,  fill=white,       draw=black!80},
  colA/.style   = {minimum width=\awd-2*\bpadx, text width=\awd-2*\bpadx-1.6mm},
  colB/.style   = {minimum width=\bwd-2*\bpadx, text width=\bwd-2*\bpadx-1.6mm},
  colC/.style   = {minimum width=\cwd-2*\bpadx, text width=\cwd-2*\bpadx-1.6mm},
  colD/.style   = {minimum width=\dwd-2*\bpadx, text width=\dwd-2*\bpadx-1.6mm},
  reg/.style    = {draw, rounded corners=2.4mm, inner sep=0pt,
                   minimum width=8.0mm, minimum height=4.2mm,
                   font=\xFbdy\bfseries, line width=0.5pt},
  regtr/.style  = {reg, fill=black!10, draw=black!80},
  reghd/.style  = {reg, fill=white,    draw=black!80,
                   dash pattern=on 0.8mm off 0.6mm},
  cell/.style   = {font=\xFcell\bfseries, inner sep=0pt,
                   minimum width=\cellw pt, minimum height=\cellh,
                   rounded corners=\cellh/2},
  arr/.style    = {-{Latex[length=2.8pt,width=2.4pt]}, line width=0.45pt,
                   draw=black!75},
  arrcfg/.style = {-{Latex[length=3.2pt,width=2.8pt]}, line width=0.6pt,
                   draw=pactTealLine},
  lnsrc/.style  = {line width=0.6pt, draw=pactTealLine},
  arrtr/.style  = {-{Latex[length=2.8pt,width=2.4pt]}, line width=0.45pt,
                   draw=black!75, dash pattern=on 0.9mm off 0.7mm},
  albl/.style   = {font=\xFbdy, inner sep=1pt, align=center},
  band/.style   = {draw=black!60, sharp corners, line width=0.5pt},
  ttl/.style    = {font=\xFttl\bfseries, align=center, inner sep=1pt},
}%
\newcommand{\txKa}{{\xFttl\bfseries Process specification}\tier{20mm}%
   minimum time lags}%
\newcommand{\txKb}{{\xFttl\bfseries Changeover records}\tier{20mm}%
   setup times by class}%
\newcommand{\txKc}{{\xFttl\bfseries Maintenance plan}\tier{20mm}%
   planned unavailability}%
\newcommand{\txKd}{{\xFttl\bfseries Production plan}\tier{20mm}%
   job release dates}%
\newcommand{\txDesc}{{\xFttl\bfseries Constraint descriptor}\tier{27mm}%
   $c=(A,\ell,S,W,\rho)$}%
\newcommand{\txBa}{{\xFttl\bfseries (i) One environment}\tier{32mm}%
   job- and machine-side delay}%
\newcommand{\txBb}{{\xFttl\bfseries (ii) Shared state and mask}}%
\newcommand{\txBc}{{\xFttl\bfseries (iii) Makespan estimate}\tier{32mm}%
   {\xFsm lower bound, exact at completion}\\[0.5pt]%
   \mbox{$R_t=\hat{C}(s_t;c)-\hat{C}(s_{t+1};c)$}}%
\newcommand{\txPol}{{\fontsize{15}{15}\selectfont\faProjectDiagram}\\[3pt]%
   {\xFttl\bfseries PACT policy}}%
\newcommand{\txSch}{{\xFttl\bfseries Schedule}\tier{14mm}validated}%
\newcommand{\xMeasure}[3]{\setbox0=\hbox{\begin{tikzpicture}[font=\xFbdy]
  \node[#2] (xm) {#3};
  \path let \p1=($(xm.north)-(xm.south)$) in \pgfextra{\xdef#1{\y1}};
  \end{tikzpicture}}}%
\xMeasure{\hKa}{src, colA}{\txKa}\xMeasure{\hKb}{src, colA}{\txKb}%
\xMeasure{\hKc}{src, colA}{\txKc}\xMeasure{\hKd}{src, colA}{\txKd}%
\xMeasure{\hDesc}{cfg, colB}{\txDesc}%
\xMeasure{\hBa}{mech, colC}{\txBa}\xMeasure{\hBb}{mech, colC}{\txBb}%
\xMeasure{\hBc}{cert, colC}{\txBc}%
\xMeasure{\hPol}{pol, colD}{\txPol}\xMeasure{\hSch}{outc, colD}{\txSch}%
\pgfmathsetmacro{\hRec}{max(\hKa,\hKb,\hKc,\hKd)}%
\pgfmathsetmacro{\hRa}{max(\hRec,\hDesc,\hBa)}%
\pgfmathsetmacro{\hRb}{max(\hRec,\hBb)}%
\pgfmathsetmacro{\hRc}{max(\hBc,\hSch)}%
\pgfmathsetmacro{\cellw}{(\bwd-2*\bpadx-3*\cellgx)/4}%
\pgfmathsetmacro{\gridh}{4*\cellh+3*\cellgy}%
\pgfmathsetmacro{\hIn}{max(\hRa+\hRb+\hRc+2*\rowgap, 4*\hRec+3*\recgap,
  \hRa+4.4mm+\gridh+2.9mm+1.6mm)}%
\pgfmathsetmacro{\gapr}{(\hIn-\hRa-\hRb-\hRc)/2}%
\pgfmathsetmacro{\gapk}{(\hIn-4*\hRec)/3}%
\pgfmathsetmacro{\latdrop}{4.4mm+0.5*max(0, \hIn-\hRa-4.4mm-\gridh-2.9mm-1.6mm)}%
\pgfmathsetmacro{\yRb}{-(\hRa/2+\gapr+\hRb/2)}%
\pgfmathsetmacro{\yRc}{\yRb-(\hRb/2+\gapr+\hRc/2)}%
\FigBox{\resizebox{\linewidth}{!}{%
\begin{tikzpicture}[
  font=\xFbdy,
  every node/.style = {text=black},
]
\okabeito
\coordinate (aWl) at (0,0);
\coordinate (aWr) at ([xshift=\awd] aWl);
\coordinate (bWl) at ([xshift=\gab] aWr);
\coordinate (bWr) at ([xshift=\bwd] bWl);
\coordinate (cWl) at ([xshift=\gbc] bWr);
\coordinate (cWr) at ([xshift=\cwd] cWl);
\coordinate (dWl) at ([xshift=\gcd] cWr);
\coordinate (dWr) at ([xshift=\dwd] dWl);
\coordinate (aCx) at ($(aWl)!0.5!(aWr)$);
\coordinate (bCx) at ($(bWl)!0.5!(bWr)$);
\coordinate (cCx) at ($(cWl)!0.5!(cWr)$);
\coordinate (dCx) at ($(dWl)!0.5!(dWr)$);
\coordinate (r1) at (0,0);
\coordinate (r2) at (0,\yRb pt);
\coordinate (r3) at (0,\yRc pt);

\node[mech, colC, minimum height=\hRa pt] (b1) at (cCx |- r1) {\txBa};
\node[mech, colC, minimum height=\hRb pt] (b2) at (cCx |- r2) {\txBb};
\node[cert, colC, minimum height=\hRc pt] (b3) at (cCx |- r3) {\txBc};
\draw[arr] (b1) -- (b2);
\draw[arr] (b2) -- (b3) node[albl, midway, right=1pt] {state $s$};

\coordinate (bandtop) at ([yshift= \bpad] b1.north);
\coordinate (bandbot) at ([yshift=-\bpad] b3.south);

\foreach \k/\tx [count=\i from 0] in {k1/\txKa, k2/\txKb, k3/\txKc, k4/\txKd}{
  \pgfmathsetmacro{\yK}{\hRa/2-\hRec/2-\i*(\hRec+\gapk)}
  \node[src, colA, minimum height=\hRec pt] (\k) at (aCx |- {0,\yK pt}) {\tx};
}

\node[cfg, colB, minimum height=\hRa pt] (desc) at (bCx |- r1) {\txDesc};

\coordinate (latTop) at ([yshift=-\latdrop pt] desc.south);
\foreach \r/\c/\nm in {0/0/N, 0/1/R, 0/2/W, 0/3/WR,
                       1/0/L, 1/1/LR, 1/2/LW, 1/3/LWR,
                       2/0/S, 2/1/SR, 3/0/LS, 3/1/LSR}{
  \node[regtr, cell] (g\r\c) at ([xshift=(\c-1.5)*(\cellw pt+\cellgx),
    yshift=-\cellh/2-\r*(\cellh+\cellgy)] bCx |- latTop) {\nm};
}
\foreach \r/\c/\nm in {2/2/SW, 2/3/SWR, 3/2/LSW, 3/3/LSWR}{
  \node[reghd, cell] (g\r\c) at ([xshift=(\c-1.5)*(\cellw pt+\cellgx),
    yshift=-\cellh/2-\r*(\cellh+\cellgy)] bCx |- latTop) {\nm};
}
\draw[arrcfg] (desc.south) -- (bCx |- latTop)
  node[albl, midway, right=1pt] {bits $A$};

\node[regtr, minimum width=3.4mm, minimum height=2.1mm, rounded corners=1mm,
      inner sep=0pt, line width=0.35pt, anchor=west] (lgTr)
  at ([xshift=-13.6mm, yshift=-2.9mm] bCx |- g30.south) {};
\node[anchor=west, inner sep=1.2pt] (lgTrT) at (lgTr.east) {trained};
\node[reghd, minimum width=3.4mm, minimum height=2.1mm, rounded corners=1mm,
      inner sep=0pt, line width=0.6pt,
      dash pattern=on 0.45mm off 0.35mm, anchor=west] (lgHd)
  at ([xshift=2.4mm] lgTrT.east) {};
\node[anchor=west, inner sep=1.2pt] at (lgHd.east) {held out};

\pgfmathsetmacro{\yPol}{(\hRa/2+\yRb-\hRb/2)/2}%
\pgfmathsetmacro{\hPolSpan}{\hRa+\gapr+\hRb}%
\pgfmathsetmacro{\yPolIn}{\yRb-\hRb/2+2.2*2.845}%
\node[pol, colD, minimum height=\hPolSpan pt] (pol) at (dCx |- {0,\yPol pt}) {\txPol};
\node[outc, colD, minimum height=\hRc pt] (sch) at (dCx |- r3) {\txSch};
\draw[arr] (pol.south) -- (sch.north);

\begin{scope}[on background layer]
  \fill[black!4] (aWl |- bandbot) rectangle (aWr |- bandtop);
  \fill[black!4] (bWl |- bandbot) rectangle (bWr |- bandtop);
  \fill[black!4] (cWl |- bandbot) rectangle (cWr |- bandtop);
  \fill[black!4] (dWl |- bandbot) rectangle (dWr |- bandtop);
\end{scope}
\draw[band] (aWl |- bandbot) rectangle (aWr |- bandtop);
\draw[band] (bWl |- bandbot) rectangle (bWr |- bandtop);
\draw[band] (cWl |- bandbot) rectangle (cWr |- bandtop);
\draw[band] (dWl |- bandbot) rectangle (dWr |- bandtop);

\coordinate (bus) at ($(aWr)!0.5!(bWl)$);
\foreach \k/\r in {k1/L, k2/S, k3/W, k4/R}{
  \draw[lnsrc] ([xshift=0.3mm] aWr |- \k) -- (bus |- \k)
    node[albl, midway, above=0pt] {$\r$};
}
\draw[lnsrc] (bus |- k4) -- (bus |- k1);
\draw[arrcfg] (bus |- desc) -- ([xshift=-0.8mm] bWl |- desc);
\draw[arrcfg] ([xshift=0.7mm] bWr |- b1) -- ([xshift=-0.8mm] cWl |- b1)
  node[albl, midway, above=0pt] {$c$};
\draw[arr] ([xshift=0.7mm] cWr |- b2) -- ([xshift=-0.8mm] dWl |- b2);
\node[albl, anchor=south west] at ([xshift=0.35mm] cWr |- b2) {state\\[-1pt]$+$ mask};
\draw[arr] ([xshift=-0.7mm] dWl |- b1) -- ([xshift=0.8mm] cWr |- b1)
  node[albl, midway, above=0pt] {action};
\coordinate (rwX) at ($(cWr)!0.5!(dWl)$);
\draw[arrtr] ([xshift=0.7mm] cWr |- b3) -- (rwX |- b3) -- (rwX |- {0,\yPolIn pt})
  -- (pol.west |- {0,\yPolIn pt});
\node[albl, anchor=north] at ($(cWr |- b3)!0.5!(dWl |- b3) + (0,-0.9mm)$) {reward};

\coordinate (topline) at ([yshift=0.8mm] bandtop);
\node[ttl, anchor=south, text width=\awd] at (aCx |- topline) {(a)\ \ Plant knowledge};
\node[ttl, anchor=south, text width=\bwd] at (bCx |- topline) {(b)\ \ Descriptor};
\node[ttl, anchor=south, text width=\cwd] at (cCx |- topline) {(c)\ \ One environment, one reward};
\node[ttl, anchor=south, text width=\dwd] at (dCx |- topline) {(d)\ \ One policy};

\end{tikzpicture}}}
\caption{Components of the PACT framework. The plant records in (a) supply the
time lags ($L$), the sequence-dependent setups ($S$), the unavailability
windows ($W$), and the release dates ($R$). In (b), the active rules name each
of the \SxtComboN{} combinations, with $N$ for none, and dashed borders
identify the four held-out combinations. Shaded boxes are the descriptor and
the parts that read it. The reward arrow is dashed because the reward acts
during training only.}
\label{fig:overview}
\end{figure*}
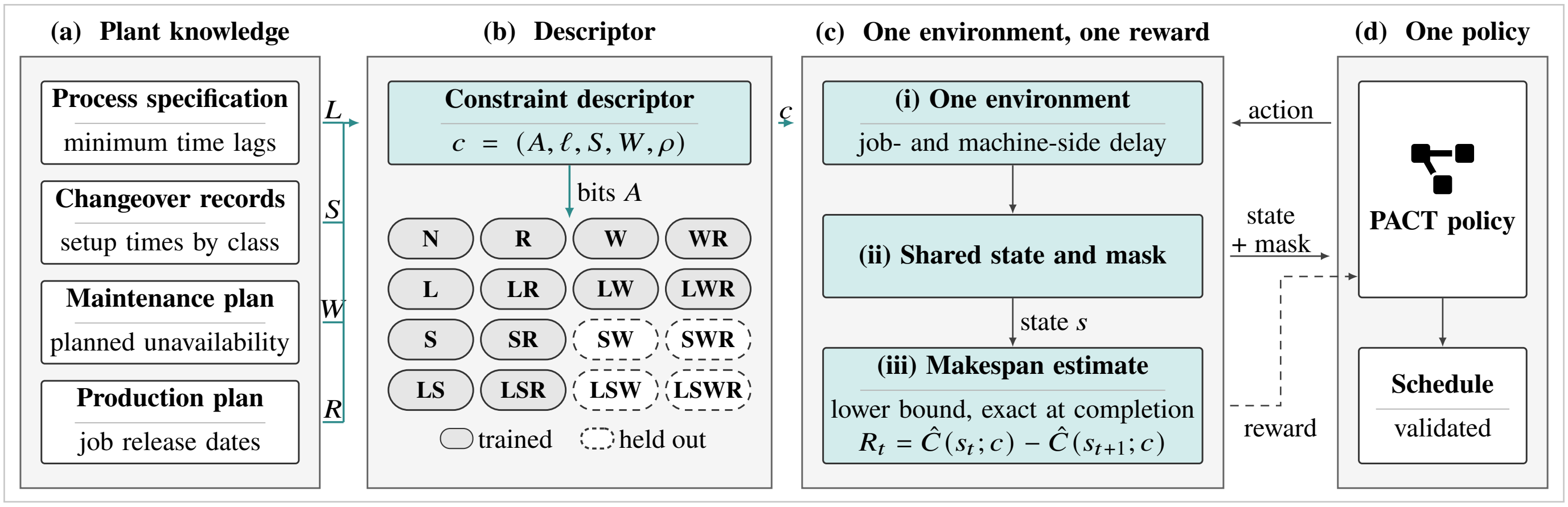

%% file: s4_reward.tex
\subsection{Makespan Estimate and Lower Bound}\label{sec:theory-bound}\label{sec:theory}
The estimate follows each job chain, as in Zhang et al.~\cite{ppvcfjsp2026},
and adds one setup term. On machine $k$, a lower bound on the machine-side
delay of $(i,j)$ is the \emph{minimum-setup term}
\begin{equation}
\underline{\delta}(i,j,k;c) \;=\;
a_S \min_{\lambda \in \{1,\dots,K,\iota\}} S[\lambda, \tau_i].
\label{eq:envelope}
\end{equation}
Given a partial schedule $s$, let $j_i^\ast$ be job $i$'s first unscheduled
operation, so that operations with $j<j_i^\ast$ are scheduled and
$j_i^\ast=n_i{+}1$ at a terminal state. Define recursively
\begin{equation}
\hat{c}_{i,j} =
\begin{cases}
C_{ij} & j < j_i^\ast,\\[2pt]
\hat{c}_{i,j-1} + a_L \ell_{i,j-1} + m_{ij}
& j \ge j_i^\ast,
\end{cases}
\label{eq:recursion}
\end{equation}
where $m_{ij} = \min_{k \in \mathcal{M}_{ij}}[\,p_{ijk} +
\underline{\delta}(i,j,k;c)\,]$, $\ell_{i,0} := 0$, and $\hat{c}_{i,0} :=
a_R\rho_i$, the job-ready time of $(i,1)$. The \emph{makespan estimate} is
$\hat{C}(s;c) = \max_i \hat{c}_{i,n_i}$. A window needs no term,
because it only delays a start. A feasible schedule respects job
precedence, machine capacity, and the active rules of $c$ with attached
setups.

\begin{lemma}[Attached setups are additive after readiness]
\label{lem:attached}
Every feasible schedule under $c$ runs $(i,j)$ on some $k$ with
\[
C_{ij} \;\ge\; \mathrm{ready}(i,j) + \underline{\delta}(i,j,k;c) + p_{ijk},
\]
where $\mathrm{ready}(i,j)$, equal to $C_{i,j-1} + a_L \ell_{i,j-1}$ for
$j > 1$ and to $a_R\rho_i$ for $j = 1$, is the job-ready time of $(i,j)$.
\end{lemma}

\begin{proposition}[Lower bound under every rule combination]
\label{thm:uniform}
For every $c \in \mathfrak{F}_{\mathrm{LSWR}}$, every reachable partial schedule $s$,
and every feasible completion $Z$ of $s$ under $c$:
(a)~$\hat{C}(s;c) \le C_{\max}(Z)$;
(b)~at every terminal state $\hat{C}(s_T;c) = C_{\max}(s_T)$;
(c)~$\hat{C}(s_0;c)$ does not depend on the actions.
\end{proposition}

The proof applies Lemma~\ref{lem:attached} along each job chain by
induction, and without the attached convention the estimate can exceed the
makespan (Supplementary Sections~S3 and~S3.2).

The two roles of the estimate rest on different parts of the proposition.
The reward needs only parts~(b) and~(c), which meet the two conditions of
Section~\ref{sec:family-problem}, so Eq.~\eqref{eq:return} holds under every
combination, including the \NumWord{\SxtHeldN} held out of training. Part~(a) provides a lower bound for assessing schedule quality\phantomsection\label{sec:theory-use}: at each dispatch the final
makespan cannot fall below $\hat C(s_t;c)$, and before scheduling,
$\hat C(s_0;c)$ bounds the makespan of every feasible schedule under $c$,
including schedules that hold a machine idle, and hence the optimal makespan.
The gap of a schedule from this instance bound, relative to the bound, is thus
an upper bound on its optimality gap. The best-known makespan is the shortest validated
makespan found in this study for the instance under its combination. Because
the instance bound omits waits for busy machines, it averages
\SxtLbrTenChainOverBest\% of that makespan at the training size but
\SxtLbrEightyChainOverBest\% at \PbsEightyModules{} modules. The larger of
this bound and the machine-load bound
(Supplementary Section~S3.4) averages
\SxtBkTenLbTwoOverBest\%, \SxtBkFiftyLbTwoOverBest\%, and \SxtBkEightyLbTwoOverBest\%
of the best-known makespan at \LoadTenJobs{},
\PbsFiftyModules{}, and \PbsEightyModules{} modules, so a planner reads both
and keeps the larger.

\phantomsection\label{sec:theory-further}%
The proposition extends to a further rule type that meets
Definition~\ref{def:family} if the recursion adds no machine-side term for
that rule (Supplementary Section~S3.1).

%% file: s5_system.tex
\subsection{Network and Training}\label{sec:method}\label{sec:method-env}\label{sec:method-training}\label{sec:method-backbone}\label{sec:method-cond}
PACT adopts the attention layers, layer widths, actor, and training-only
critic of the published dual-attention network~\cite{wang2024daniel}
unchanged and alters only what the network reads. Besides the features common
to FJSP policies, an operation node carries three rule channels: its lag
$\ell_{ij}$, the second lag channel of Zhang et al.~\cite{ppvcfjsp2026}, and
the time until its job is released, which is zero once the job is released. A
machine node incorporates two additional features: the
minimum setup time it could incur next and the time to its next window. Every
operation and machine channel is standardized over the
remaining nodes of its kind at each decision, so an inactive rule gives a
channel of zeros. The descriptor itself is not an input: the rule combination
reaches the network only through these relative magnitudes and the mask, and
the policy has the size of one specialist (\grp{\SxtParams} parameters; a
specialist of a combination without release dates omits the release channel,
which is zero there, and has \grp{\SxtParamsNonR}).

The policy is trained by proximal policy optimization~\cite{schulman2017ppo}
on the undiscounted return, for which Eq.~\eqref{eq:return} holds on each
instance and descriptor. Times and rewards are divided by the largest
processing time $P_B$ among the instances in an update, so the identity holds
on this normalized time axis, the return weights each batch $B$ by $1/P_B$, and
training seeks the minimizer of the weighted makespan
\begin{equation}
\theta^\ast \in \arg\min_{\theta}\;
\mathbb{E}_{B}\Bigl[\frac{1}{P_B}\sum_{(I,c) \in B} C_{\max}(s_T)\Bigr],
\qquad a_t \sim \pi_\theta(\cdot \mid s_t),
\label{eq:objective}
\end{equation}
where each batch holds \SxtEnvs{} generated instances with the parameter
ranges of the factory benchmark, each under one of the \SxtTrainN{} training
combinations in equal expected shares. These are all combinations except the
\NumWord{\SxtHeldN} in which setups and windows are jointly active, $SW$, $LSW$,
$SWR$, and $LSWR$. Holding them out tests whether the policy composes two
machine-side rules that it never met jointly, with and without lags and
release dates. Training
runs for \grp{\SxtPolUpdates} updates, about \grp{\SxtPolEpisodesPerCombo}
episodes per training combination, and keeps the checkpoint with the lowest
validation score (Supplementary Sections~S2.6
and~S6.1).

\subsection{Configuration Checks}\label{sec:method-checks}
Of the seven configuration checks in Table~\ref{tab:checks}, C1 to C5 and C7
test a revised descriptor before it reaches the policy, and C6 tests each
schedule before its release; C4 only warns. In the organizational check C7, an
engineer reconciles the descriptor with its source records and signs it off,
because a well-formed record can still misstate the rules in force. The validator of check C6, implemented independently of the environment,
rebuilds every setup block and tests eligibility, precedence with lags,
release dates, machine overlaps, windows, and the attached convention; a
schedule that fails
is replaced by a validated fallback schedule from a dispatching rule or a
solver (Supplementary Fig.~S1). In a fault-injection test with
\SxtFiTrialsPerClass{} trials for each of \SxtFiClassN{} error classes
(\SxtFiDescClassN{} in descriptors and \SxtFiSchedClassN{} in schedules,
including \NumWord{\SxtFiReleaseClassN} for release dates), the intended check
caught every injected error, and none of \grp{\SxtFiDescN} valid descriptors
or \grp{\SxtFiSchedN} valid schedules raised an alarm. Such a test covers only the errors for which a check is written; the plant
declarations behind C2 and C5 and the sign-off of C7 lie outside it
(Section~\ref{sec:disc-limits}).

\begin{table}[!t]
\centering
\caption{Configuration checks on each revised descriptor and each schedule.}
\label{tab:checks}
\footnotesize
\setlength{\tabcolsep}{3pt}
\begin{tabularx}{\linewidth}{@{}l l >{\raggedright\arraybackslash}X@{}}
\toprule
check & basis & error it catches \\
\midrule
C1 schema and values & code & negative lag, setup, or release date, overlapping windows, unknown class, bits that disagree with the parameters \\
C2 setup convention & plant & changeovers that may start before the job arrives \\
C3 rule types & code & an active rule type that the environment does not implement \\
C4 magnitude range & code & parameters outside the training ranges (warning only) \\
C5 applicability & plant & a finite buffer that blocks a station \\
C6 schedule validation & code & a schedule that violates the descriptor \\
C7 source reconciliation & procedure & a descriptor that disagrees with its source records \\
\bottomrule
\end{tabularx}
\end{table}

%% file: s6_setup.tex
\subsection{Factory Benchmark}\label{sec:setup-bench}
The factory benchmark models the case study, a PPVC factory, with modules as
jobs and stations as machines. Job routes
and precedence follow the national prefabrication
guidebook~\cite{bca2017ppvc}, lag ranges come from Zhang et
al.~\cite{ppvcfjsp2026}, durations are estimated, and setups, windows, and
release dates are generated (Supplementary Table~S3). Release
dates are integer hours, drawn for each job uniformly from 0 to $\lfloor
\RelDrawFrac\,H \rfloor$, where $H$ is the job-chain horizon of the base instance
(Supplementary Section~S4.2). A base instance keeps its
rule parameters, release dates included, under every combination, so
comparisons across combinations are paired. Policies are trained on
\LoadTenJobs{} modules. Production batches of \PbsFiftyModules{} and
\PbsEightyModules{} modules fill about two and three floors of a residential block of about
\ModulesPerFloor{} modules per floor.

\ifnum\SxtPolSpecTenSecEquivOneN=\numexpr\SxtComboN-1\relax\else\errmessage{V-E: secondary reading not all but one}\fi
\mainWord{SxtMaskValiChoiceAllTen}{same}\mainWord{SxtMaskValiChoiceAllPub}{same}%
\mainWord{SxtMaskTestChoiceAllTen}{same}\mainWord{SxtMaskTestChoiceAllPub}{same}%
\subsection{Public Benchmark}\label{sec:setup-public}
A second benchmark places the same four rules on published FJSP instances,
with release dates drawn by the same procedure on the horizon of each instance
(Supplementary Section~S4.4). Its training instances
come from the SD2 distribution~\cite{wang2024daniel}, and its test sets are
the SD2 sets at $10\times5$ and $20\times10$, the Brandimarte
set~\cite{brandimarte1993routing}, and the three Hurink
sets~\cite{hurink1994tabu}. Validation with the best of four dispatching rules
selects the mask of each benchmark.

\subsection{Research Questions}\label{sec:setup-rq}
The experiments answer five research questions (RQs), and
Section~\ref{sec:results} reports them in this order.
\begin{enumerate}
\item[RQ1] Does one policy trained once give schedules equivalent to those of a
  specialist on each of the \SxtComboN{} combinations, including the
  \NumWord{\SxtHeldN} held out of training?
\item[RQ2] Why use one policy rather than several specialists, and how do the
  reward and the estimate affect the match?
\item[RQ3] How far are the policy's schedules from the best-known makespan
  and from a lower bound?
\item[RQ4] Under what conditions does the policy exhibit performance limitations?
\item[RQ5] What does a rule change cost with one policy and with one
  specialist per combination?
\end{enumerate}

\subsection{Comparison Methods}\label{sec:setup-baselines}
A \emph{specialist} is a policy with the same network and recipe trained on
one combination for \grp{\SxtSpecUpdates} updates. As a robustness check, the
\emph{budget-sharing specialists} split the policy's updates equally, so that
the \SxtSpecN{} together use as many updates as the policy. The
\emph{single-rule control} trains on $N$, $L$, $S$, $W$, and $R$ only. The
\emph{best dispatching rule} is the best of four priority
rules~\cite{haupt1989priority} on each instance, and the \emph{best of seven
rules} adds three rules that read the parameters of the timing rules
(Supplementary Section~S5.1). \emph{The HGNN scheduler} is
the heterogeneous graph neural network of Song et al.~\cite{song2023fjsp},
trained with the PACT reward in the same environment on the same combinations
for the same number of updates. It reads the feature set of its released code
and, of the policy's rule channels, only the time until a job is released.
Two \emph{reference searches} start from the schedule of the best dispatching
rule: CP-SAT~\cite{perron2024cpsat} with
large-neighborhood search, and a memetic algorithm that combines the genetic
algorithm and tabu search of Li and Gao~\cite{li2016hybrid} with the setup
moves of Shen et al.~\cite{shen2018solving} (Supplementary
Section~S5). The best-known makespan of an instance is the
shortest makespan among all validated schedules of this study. Run in this
implementation with its released weights, the published backbone~\cite{wang2024daniel}
reproduces its published greedy makespans on all \RepSDTwoInstN{} instances of
the SD2 test set at $10\times5$ and all \RepBrandInstN{} Brandimarte instances.

\subsection{Statistical Protocol}\label{sec:setup-stats}
The makespan difference of two methods is the first method's makespan minus
the second's, in percent of the latter, so a negative value favors the first
method. Its 95\% interval comes from a bootstrap that resamples training-seed
pairs and base instances, keeping all combinations of a base instance
together (Supplementary Section~S7). Against a specialist or the single-rule
control, the primary margin is \EqMargin\% (one to three hours at the
training size, shorter than the \OpDurMedian\,h median operation),
and a second margin is 0.5\%. A method
whose interval lies strictly inside $\pm$\EqMargin\% is equivalent to the comparator, and otherwise one whose interval has its upper end below $+$\EqMargin\% is
non-inferior; for any other interval, equivalence is not shown. An interval wholly below or above zero places the first
method ahead or behind; against a dispatching rule on a single combination, this also
requires one-sided rejection at $0.05$ after Holm's adjustment, and two methods whose interval
contains zero are not distinguishable.

The comparison with the specialists followed a stopping criterion fixed before
any test makespan was computed: if any five-seed interval contained zero and reached
the margin, five further seeds of the policy and of every specialist were
trained. The criterion was met under $\SxtPolSpecFiveInconclOneCombos$, so this
comparison uses \SxtPolSeedN{} seeds and every other analysis
\NumWord{\SxtSeedN} unless stated. Because the procedure looks at the data twice,
at \NumWord{\SxtSeedN} and at \SxtPolSeedN{} seeds, its verdicts use
\SxtAdjLevel\% intervals, which keep the one-sided error over both looks at the
level of a single 95\% interval. With the secondary 95\% intervals, the policy is
equivalent on \SxtPolSpecTenSecEquivOneN{} combinations, all except
$\SxtPolSpecTenSecNotEquivOneCombos$.

%% file: s7_results_q1.tex
\ifnum\SxtPolSpecTenHeldEquivOneN=\SxtHeldN\relax\else\errmessage{RQ1:held-out}\fi
\mainWord{SxtPolSpecTenInconclOneCombos}{W}\mainWord{SxtPolSpecTenInferiorOneCombos}{N}%
\ifnum\SxtPolSpecTenNonInfOneN=0 \else\errmessage{RQ1:non-inferior}\fi
\ifdim\SxtPolSpecTenWLo pt<0pt\else\errmessage{RQ1:W lo}\fi\ifdim\SxtPolSpecTenWHi pt>\EqMargin pt\else\errmessage{RQ1:W hi}\fi
\ifdim\SxtPolSpecTenNLo pt>0pt\else\errmessage{RQ1:N lo}\fi\ifdim\SxtPolSpecTenNHi pt>\EqMargin pt\else\errmessage{RQ1:N hi}\fi
\ifdim\SxtPolSpecTenN pt<\EqMargin pt\else\errmessage{RQ1:N mean}\fi
\mainWord{SxtRuleSevenPoolAllDir}{ahead}%
\mainWord{SxtRuleSevenBehindCombos}{S, SR, LSR}\mainWord{SxtPubSdTenPolSpecPoolAllVOne}{equivalent}%
\mainWord{SxtPubEdataPolSpecPoolAllVOne}{equivalent}%
\def\qoneNi#1{\mainWord{SxtPub#1PolSpecPoolAllVOne}{non-inferior only}}%
\qoneNi{SdTwenty}\qoneNi{Brand}\qoneNi{Rdata}\qoneNi{Vdata}%
\def\qoneAh#1{\mainWord{SxtPub#1PolSpecPoolAllDir}{ahead}}%
\qoneAh{SdTwenty}\qoneAh{Brand}\qoneAh{Edata}\qoneAh{Rdata}\qoneAh{Vdata}%
\ifnum\SxtShareTotalUpdates=\SxtPolUpdates\relax\else\errmessage{RQ1:share updates}\fi
\mainWord{SxtSharePoolAllDir}{ahead}%
\def\qoneSb#1{\ifdim\csname SxtShare#1Lo\endcsname pt>0pt \errmessage{RQ1:share behind on #1}\fi}%
\qoneSb{N}\qoneSb{L}\qoneSb{S}\qoneSb{W}\qoneSb{R}\qoneSb{LS}\qoneSb{LW}\qoneSb{LR}%
\qoneSb{SW}\qoneSb{SR}\qoneSb{WR}\qoneSb{LSW}\qoneSb{LSR}\qoneSb{LWR}\qoneSb{SWR}\qoneSb{LSWR}%
\mainWord{SxtHgnnPolPoolAllDir}{ahead}%
\ifnum\SxtHgnnSeedAgreeN=\SxtHgnnSeedN\relax\else\errmessage{RQ1:HGNN seeds}\fi
\def\qoneHa#1{\ifdim\csname SxtHgnnPol#1Hi\endcsname pt<0pt\else%
  \errmessage{RQ1:HGNN interval not below zero on #1}\fi\mainWord{SxtHgnnPol#1V}{ahead}}%
\qoneHa{N}\qoneHa{L}\qoneHa{S}\qoneHa{W}\qoneHa{R}\qoneHa{LS}\qoneHa{LW}\qoneHa{LR}%
\qoneHa{SW}\qoneHa{SR}\qoneHa{WR}\qoneHa{LSW}\qoneHa{LSR}\qoneHa{LWR}\qoneHa{SWR}\qoneHa{LSWR}%
\subsection{RQ1: One Policy Against One Specialist per Combination}\label{sec:res-e1}\label{sec:res-e3}\label{sec:res-e7}
The policy gives schedules equivalent to the specialists' at the
\EqMargin\% margin on \NumWord{\SxtPolSpecTenEquivOneN} of the \SxtComboN{}
combinations, including all \NumWord{\SxtHeldN} held out, and its
pooled difference over \SxtPolSpecTenSeedN{} training seeds is
$\SxtPolSpecTenPoolAll\%$ $[\SxtPolSpecTenPoolAllLo,\SxtPolSpecTenPoolAllHi]$
(Table~\ref{tab:main-results16}). Equivalence is not shown under $W$, whose
interval contains zero but reaches past $+$\EqMargin\%, and under $N$, whose
interval lies wholly above zero: without any timing rule, the specialist's
schedules are shorter by $\magn{\SxtPolSpecTenN}\%$ on average
(Section~\ref{sec:disc-n-w}). At equal total training effort, the policy is
ahead of the budget-sharing specialists when pooled
($\SxtSharePoolAll\%$ $[\SxtSharePoolAllLo,\SxtSharePoolAllHi]$) and
behind them on no combination (Supplementary Table~S13).
\input{t_main_results16}

Against the best of seven rules, the policy's greedy schedule is ahead when
pooled ($\SxtRuleSevenPoolAll\%$ $[\SxtRuleSevenPoolAllLo,\SxtRuleSevenPoolAllHi]$)
and on \NumWord{\SxtRuleSevenAheadN} combinations, behind on
\NumWord{\SxtRuleSevenBehindN} ($S$, $SR$, and $LSR$), and not distinguishable on the rest.
Against the HGNN scheduler, the policy is ahead when
pooled ($\SxtHgnnPolPoolAll\%$ $[\SxtHgnnPolPoolAllLo,\SxtHgnnPolPoolAllHi]$),
on each of the \NumWord{\SxtHgnnSeedN} training seeds alone, and on every
combination.

On the SD2 test set at $10\times5$, the policy trained on public instances is equivalent to the
specialists when the \SxtComboN{} combinations are pooled
($\SxtPubSdTenPolSpecPoolAll\%$
$[\SxtPubSdTenPolSpecPoolAllLo,\SxtPubSdTenPolSpecPoolAllHi]$,
\NumWord{\SxtPubSeedN} training seeds), although verdicts vary across
combinations. On the other five public test sets, again pooled
and without retraining, the policy is equivalent on Hurink edata and
non-inferior on SD2 at $20\times10$, Brandimarte, and Hurink rdata and vdata,
with every interval below
zero (Supplementary Table~S12).

%% file: t_main_results16.tex
\ifdefined\SxtPolSpecFiveN\else\errmessage{macros_tii16.tex is not loaded}\fi
\ifdefined\NumWord\else\errmessage{t_main_results16: NumWord (main.tex) is not defined}\fi
\begin{table}[!t]
\centering
\caption{Factory benchmark at the training size, \SxtComboN{} combinations: gaps
(\%) to the best-known makespan and makespan differences (\%) of the policy from
the specialists and from the best of seven dispatching rules.}
\label{tab:main-results16}
\footnotesize
\setlength{\tabcolsep}{2.2pt}
\def\tqEq{equivalent}\def\tqNi{non-inferior only}\def\tqNiB{non-inferior}
\newcommand*{\tqV}[1]{\edef\tqX{#1}\ifx\tqX\tqEq equivalent\else\ifx\tqX\tqNi non-inferior\else\ifx\tqX\tqNiB non-inferior\else not shown\fi\fi\fi}
\newcommand*{\tqS}[2]{\ifdefined\SxtPolSpecTenSeedN#1\else#2\fi}
\newcommand*{\tqG}[2]{\ifdefined#1#1\else#2\rlap{$^{\dagger}$}\fi}
\begin{tabular*}{\linewidth}{@{\extracolsep{\fill}}l c c r c l r@{}}
\toprule
 & \multicolumn{2}{c}{gap} & \multicolumn{3}{c}{policy $-$ specialist} & \multicolumn{1}{c@{}}{policy $-$} \\
\cmidrule(lr){2-3}\cmidrule(lr){4-6}\cmidrule(l){7-7}
 & policy & spec. & mean & \SxtAdjLevel\% interval & verdict & rules \\
\midrule
$N$ & $\SxtGapPolN$ & $\SxtGapSpecN$ & $\tqS{\SxtPolSpecTenN}{\SxtPolSpecFiveN}$ & $[\tqS{\SxtPolSpecTenNLo}{\SxtPolSpecFiveNLo},\tqS{\SxtPolSpecTenNHi}{\SxtPolSpecFiveNHi}]$ & \tqV{\tqS{\SxtPolSpecTenNVOne}{\SxtPolSpecFiveNVOne}} & $\SxtRuleSevenN$ \\
$L$ & $\SxtGapPolL$ & $\SxtGapSpecL$ & $\tqS{\SxtPolSpecTenL}{\SxtPolSpecFiveL}$ & $[\tqS{\SxtPolSpecTenLLo}{\SxtPolSpecFiveLLo},\tqS{\SxtPolSpecTenLHi}{\SxtPolSpecFiveLHi}]$ & \tqV{\tqS{\SxtPolSpecTenLVOne}{\SxtPolSpecFiveLVOne}} & $\SxtRuleSevenL$ \\
$S$ & $\SxtGapPolS$ & $\SxtGapSpecS$ & $\tqS{\SxtPolSpecTenS}{\SxtPolSpecFiveS}$ & $[\tqS{\SxtPolSpecTenSLo}{\SxtPolSpecFiveSLo},\tqS{\SxtPolSpecTenSHi}{\SxtPolSpecFiveSHi}]$ & \tqV{\tqS{\SxtPolSpecTenSVOne}{\SxtPolSpecFiveSVOne}} & $\SxtRuleSevenS$ \\
$W$ & $\SxtGapPolW$ & $\SxtGapSpecW$ & $\tqS{\SxtPolSpecTenW}{\SxtPolSpecFiveW}$ & $[\tqS{\SxtPolSpecTenWLo}{\SxtPolSpecFiveWLo},\tqS{\SxtPolSpecTenWHi}{\SxtPolSpecFiveWHi}]$ & \tqV{\tqS{\SxtPolSpecTenWVOne}{\SxtPolSpecFiveWVOne}} & $\SxtRuleSevenW$ \\
$R$ & $\tqG{\SxtGapPolR}{\SxtGapPolProvR}$ & $\tqG{\SxtGapSpecR}{\SxtGapSpecProvR}$ & $\tqS{\SxtPolSpecTenR}{\SxtPolSpecFiveR}$ & $[\tqS{\SxtPolSpecTenRLo}{\SxtPolSpecFiveRLo},\tqS{\SxtPolSpecTenRHi}{\SxtPolSpecFiveRHi}]$ & \tqV{\tqS{\SxtPolSpecTenRVOne}{\SxtPolSpecFiveRVOne}} & $\SxtRuleSevenR$ \\
$LS$ & $\SxtGapPolLS$ & $\SxtGapSpecLS$ & $\tqS{\SxtPolSpecTenLS}{\SxtPolSpecFiveLS}$ & $[\tqS{\SxtPolSpecTenLSLo}{\SxtPolSpecFiveLSLo},\tqS{\SxtPolSpecTenLSHi}{\SxtPolSpecFiveLSHi}]$ & \tqV{\tqS{\SxtPolSpecTenLSVOne}{\SxtPolSpecFiveLSVOne}} & $\SxtRuleSevenLS$ \\
$LW$ & $\SxtGapPolLW$ & $\SxtGapSpecLW$ & $\tqS{\SxtPolSpecTenLW}{\SxtPolSpecFiveLW}$ & $[\tqS{\SxtPolSpecTenLWLo}{\SxtPolSpecFiveLWLo},\tqS{\SxtPolSpecTenLWHi}{\SxtPolSpecFiveLWHi}]$ & \tqV{\tqS{\SxtPolSpecTenLWVOne}{\SxtPolSpecFiveLWVOne}} & $\SxtRuleSevenLW$ \\
$LR$ & $\tqG{\SxtGapPolLR}{\SxtGapPolProvLR}$ & $\tqG{\SxtGapSpecLR}{\SxtGapSpecProvLR}$ & $\tqS{\SxtPolSpecTenLR}{\SxtPolSpecFiveLR}$ & $[\tqS{\SxtPolSpecTenLRLo}{\SxtPolSpecFiveLRLo},\tqS{\SxtPolSpecTenLRHi}{\SxtPolSpecFiveLRHi}]$ & \tqV{\tqS{\SxtPolSpecTenLRVOne}{\SxtPolSpecFiveLRVOne}} & $\SxtRuleSevenLR$ \\
$SW^{\ast}$ & $\SxtGapPolSW$ & $\SxtGapSpecSW$ & $\tqS{\SxtPolSpecTenSW}{\SxtPolSpecFiveSW}$ & $[\tqS{\SxtPolSpecTenSWLo}{\SxtPolSpecFiveSWLo},\tqS{\SxtPolSpecTenSWHi}{\SxtPolSpecFiveSWHi}]$ & \tqV{\tqS{\SxtPolSpecTenSWVOne}{\SxtPolSpecFiveSWVOne}} & $\SxtRuleSevenSW$ \\
$SR$ & $\tqG{\SxtGapPolSR}{\SxtGapPolProvSR}$ & $\tqG{\SxtGapSpecSR}{\SxtGapSpecProvSR}$ & $\tqS{\SxtPolSpecTenSR}{\SxtPolSpecFiveSR}$ & $[\tqS{\SxtPolSpecTenSRLo}{\SxtPolSpecFiveSRLo},\tqS{\SxtPolSpecTenSRHi}{\SxtPolSpecFiveSRHi}]$ & \tqV{\tqS{\SxtPolSpecTenSRVOne}{\SxtPolSpecFiveSRVOne}} & $\SxtRuleSevenSR$ \\
$WR$ & $\tqG{\SxtGapPolWR}{\SxtGapPolProvWR}$ & $\tqG{\SxtGapSpecWR}{\SxtGapSpecProvWR}$ & $\tqS{\SxtPolSpecTenWR}{\SxtPolSpecFiveWR}$ & $[\tqS{\SxtPolSpecTenWRLo}{\SxtPolSpecFiveWRLo},\tqS{\SxtPolSpecTenWRHi}{\SxtPolSpecFiveWRHi}]$ & \tqV{\tqS{\SxtPolSpecTenWRVOne}{\SxtPolSpecFiveWRVOne}} & $\SxtRuleSevenWR$ \\
$LSW^{\ast}$ & $\SxtGapPolLSW$ & $\SxtGapSpecLSW$ & $\tqS{\SxtPolSpecTenLSW}{\SxtPolSpecFiveLSW}$ & $[\tqS{\SxtPolSpecTenLSWLo}{\SxtPolSpecFiveLSWLo},\tqS{\SxtPolSpecTenLSWHi}{\SxtPolSpecFiveLSWHi}]$ & \tqV{\tqS{\SxtPolSpecTenLSWVOne}{\SxtPolSpecFiveLSWVOne}} & $\SxtRuleSevenLSW$ \\
$LSR$ & $\tqG{\SxtGapPolLSR}{\SxtGapPolProvLSR}$ & $\tqG{\SxtGapSpecLSR}{\SxtGapSpecProvLSR}$ & $\tqS{\SxtPolSpecTenLSR}{\SxtPolSpecFiveLSR}$ & $[\tqS{\SxtPolSpecTenLSRLo}{\SxtPolSpecFiveLSRLo},\tqS{\SxtPolSpecTenLSRHi}{\SxtPolSpecFiveLSRHi}]$ & \tqV{\tqS{\SxtPolSpecTenLSRVOne}{\SxtPolSpecFiveLSRVOne}} & $\SxtRuleSevenLSR$ \\
$LWR$ & $\tqG{\SxtGapPolLWR}{\SxtGapPolProvLWR}$ & $\tqG{\SxtGapSpecLWR}{\SxtGapSpecProvLWR}$ & $\tqS{\SxtPolSpecTenLWR}{\SxtPolSpecFiveLWR}$ & $[\tqS{\SxtPolSpecTenLWRLo}{\SxtPolSpecFiveLWRLo},\tqS{\SxtPolSpecTenLWRHi}{\SxtPolSpecFiveLWRHi}]$ & \tqV{\tqS{\SxtPolSpecTenLWRVOne}{\SxtPolSpecFiveLWRVOne}} & $\SxtRuleSevenLWR$ \\
$SWR^{\ast}$ & $\tqG{\SxtGapPolSWR}{\SxtGapPolProvSWR}$ & $\tqG{\SxtGapSpecSWR}{\SxtGapSpecProvSWR}$ & $\tqS{\SxtPolSpecTenSWR}{\SxtPolSpecFiveSWR}$ & $[\tqS{\SxtPolSpecTenSWRLo}{\SxtPolSpecFiveSWRLo},\tqS{\SxtPolSpecTenSWRHi}{\SxtPolSpecFiveSWRHi}]$ & \tqV{\tqS{\SxtPolSpecTenSWRVOne}{\SxtPolSpecFiveSWRVOne}} & $\SxtRuleSevenSWR$ \\
$LSWR^{\ast}$ & $\tqG{\SxtGapPolLSWR}{\SxtGapPolProvLSWR}$ & $\tqG{\SxtGapSpecLSWR}{\SxtGapSpecProvLSWR}$ & $\tqS{\SxtPolSpecTenLSWR}{\SxtPolSpecFiveLSWR}$ & $[\tqS{\SxtPolSpecTenLSWRLo}{\SxtPolSpecFiveLSWRLo},\tqS{\SxtPolSpecTenLSWRHi}{\SxtPolSpecFiveLSWRHi}]$ & \tqV{\tqS{\SxtPolSpecTenLSWRVOne}{\SxtPolSpecFiveLSWRVOne}} & $\SxtRuleSevenLSWR$ \\
\addlinespace
all & $\tqG{\SxtGapPolPoolAll}{\SxtGapPolProvPoolAll}$ & $\tqG{\SxtGapSpecPoolAll}{\SxtGapSpecProvPoolAll}$ & $\tqS{\SxtPolSpecTenPoolAll}{\SxtPolSpecFivePoolAll}$ & $[\tqS{\SxtPolSpecTenPoolAllLo}{\SxtPolSpecFivePoolAllLo},\tqS{\SxtPolSpecTenPoolAllHi}{\SxtPolSpecFivePoolAllHi}]$ & \tqV{\tqS{\SxtPolSpecTenPoolAllVOne}{\SxtPolSpecFivePoolAllVOne}} & $\SxtRuleSevenPoolAll$ \\
trained & $\tqG{\SxtGapPolPoolTrain}{\SxtGapPolProvPoolTrain}$ & $\tqG{\SxtGapSpecPoolTrain}{\SxtGapSpecProvPoolTrain}$ & $\tqS{\SxtPolSpecTenPoolTrain}{\SxtPolSpecFivePoolTrain}$ & $[\tqS{\SxtPolSpecTenPoolTrainLo}{\SxtPolSpecFivePoolTrainLo},\tqS{\SxtPolSpecTenPoolTrainHi}{\SxtPolSpecFivePoolTrainHi}]$ & \tqV{\tqS{\SxtPolSpecTenPoolTrainVOne}{\SxtPolSpecFivePoolTrainVOne}} & \textendash \\
held out & $\tqG{\SxtGapPolPoolHeld}{\SxtGapPolProvPoolHeld}$ & $\tqG{\SxtGapSpecPoolHeld}{\SxtGapSpecProvPoolHeld}$ & $\tqS{\SxtPolSpecTenPoolHeld}{\SxtPolSpecFivePoolHeld}$ & $[\tqS{\SxtPolSpecTenPoolHeldLo}{\SxtPolSpecFivePoolHeldLo},\tqS{\SxtPolSpecTenPoolHeldHi}{\SxtPolSpecFivePoolHeldHi}]$ & \tqV{\tqS{\SxtPolSpecTenPoolHeldVOne}{\SxtPolSpecFivePoolHeldVOne}} & \textendash \\
\bottomrule
\end{tabular*}
\par\vspace{3pt}
\parbox{\linewidth}{\footnotesize A negative difference means that the policy
gives the shorter schedule. $^{\ast}$Held out from the policy's
training.\ifdefined\SxtGapPolR\else\ $^{\dagger}$Best known from untimed
methods only (provisional).\fi\ Gaps are taken over the $30$ test instances with a
reference search under every combination (Supplementary Section~S5.4)
and use \SxtGapPolSeedN{} training seeds of the policy
and \ifnum\SxtGapSpecSeedNonR=\SxtGapSpecSeedWithR\relax\SxtGapSpecSeedNonR{} of
each specialist\else\SxtGapSpecSeedNonR{} of each specialist without release
dates and \NumWord{\SxtGapSpecSeedWithR} of each with them\fi; differences from
the specialists use \tqS{\SxtPolSpecTenSeedN}{\NumWord{\SxtSeedN}} seeds, and
differences from the rules \NumWord{\SxtSeedN}. The rules are the per-instance
best of the four of Section~\ref{sec:setup-baselines} and three that read the
rule data (earliest completion time, shortest setup plus processing time,
longest lag first); no pooled value exists for the trained and held-out
combinations (dash). Each verdict at the \EqMargin\% margin follows from the
\SxtAdjLevel\% interval beside it (Section~\ref{sec:setup-stats}).}
\end{table}

%% file: s7_results_q2.tex
\ifnum\SxtCrossRowsBehindN=\SxtSpecN\relax\else\errmessage{RQ2:rows}\fi
\def\qtwoEq#1{\mainWord{SxtSet#1PoolAllVOne}{equivalent}}%
\qtwoEq{StoredPair}\qtwoEq{FreshPair}\qtwoEq{StoredFour}\qtwoEq{FreshFour}%
\ifdim\SxtSetStoredLswrNHi pt<0pt\else\errmessage{RQ2:LSWR-N}\fi
\ifdim\SxtSetFreshLswrNHi pt<0pt\else\errmessage{RQ2:LSWR-N}\fi
\ifnum\SxtSetStoredFourEquivOneN=\SxtSetFreshFourEquivOneN\relax\else\errmessage{RQ2:four}\fi
\ifnum\SxtCrossTopNWN<10 \errmessage{RQ2:largest cells not under N and W}\fi
\ifnum\numexpr2*\SxtCrossTopNWLagN\relax>\SxtCrossTopNWN\relax\else\errmessage{RQ2:largest cells not mostly lags}\fi
\ifnum\SxtCrossNSpecLagBehindN=\numexpr\SxtComboN/2\relax\else\errmessage{RQ2:N specialist}\fi
\ifnum\SxtCrossAddRNeitherN=\numexpr\SxtComboN/2\relax\else\errmessage{RQ2:adding R}\fi
\ifnum\numexpr2*\SxtCrossDropRBehindN\relax>\numexpr\SxtComboN/2\relax\else\errmessage{RQ2:removing R}\fi
\mainWord{SxtCtlTrainCombos}{N, L, S, W, R}%
\ifnum\SxtCtlMultiN=\numexpr\SxtComboN-\SxtCtlTrainN\relax\else\errmessage{RQ2:control combinations of two or more rules}\fi
\ifnum\SxtCtlPolMultiEquivOneN=\SxtCtlMultiN\relax\else\errmessage{RQ2:control not equivalent on all combinations of two or more rules}\fi
\mainWord{SxtCtlPolPoolMultiVOne}{equivalent}\mainWord{SxtCtlPolNDir}{ahead}%
\ifnum\SxtAblSparsePolBehindN=\SxtComboN\relax\else\errmessage{RQ2:terminal reward not behind on every combination}\fi
\ifnum\SxtAblSparseSpecEquivOneN=0 \else\errmessage{RQ2:terminal reward equivalent to the specialists somewhere}\fi
\mainWord{SxtAblDzeroPolPoolAllDir}{neither}\mainWord{SxtAblDmaxPolPoolAllDir}{neither}%
\subsection{RQ2: Benefits and Limitations of a Unified Policy}\label{sec:res-e2}
Pooled over the \NumWord{\the\numexpr\SxtComboN-1\relax} combinations it was
not trained for, every specialist gives longer schedules than the policy
(Fig.~\ref{fig:cross-eval}). Differences are largest under $N$ and $W$,
mostly for specialists trained with lags. The maximum is for the specialist of
$\SxtCrossMaxSpec$ under $\SxtCrossMaxUnder$ ($\magn{\SxtCrossMax}\%$ longer,
$[\SxtCrossMaxLo,\SxtCrossMaxHi]$). Lags separate the combinations in both
directions, as the specialist of $N$ likewise gives longer schedules under every
combination with lags. Release dates, in contrast, separate them in one direction only: a
specialist trained without them is not distinguishable from the policy when
they are added, whereas one trained with them mostly gives longer schedules
without them.
\input{fig_cross_eval}

Two sets of specialists, fixed in advance, test whether fewer models suffice:
by lag status, the specialist of $N$ for every combination without lags and
that of $LSWR$ for every combination with them; and by lag and release status,
the specialists of $N$, $R$, $LSW$, and $LSWR$, one per status. On the test
set of Table~\ref{tab:main-results16} and on a fresh set of \SxtSetFreshInstN{}
base instances, the policy and the pair are equivalent
when pooled ($\SxtSetStoredPairPoolAll\%$
$[\SxtSetStoredPairPoolAllLo,\SxtSetStoredPairPoolAllHi]$ and
$\SxtSetFreshPairPoolAll\%$ $[\SxtSetFreshPairPoolAllLo,\SxtSetFreshPairPoolAllHi]$).
Equivalence holds on \NumWord{\SxtSetStoredPairEquivOneN} and
\NumWord{\SxtSetFreshPairEquivOneN} of the \SxtComboN{} combinations, with
equivalence not shown under $\SxtSetStoredPairNotEquivOneCombos$ and under
$\SxtSetFreshPairNotEquivOneCombos$, respectively. It is
equivalent to the four specialists as well ($\SxtSetStoredFourPoolAll\%$
$[\SxtSetStoredFourPoolAllLo,\SxtSetStoredFourPoolAllHi]$ and
$\SxtSetFreshFourPoolAll\%$ $[\SxtSetFreshFourPoolAllLo,\SxtSetFreshFourPoolAllHi]$;
\NumWord{\SxtSetStoredFourEquivOneN} combinations on each test set), so
separating the combinations also by release dates brings no consistent gain.
Alone, however, the specialist of $LSWR$ does not
suffice: under $N$, the policy's schedules are $\magn{\SxtSetStoredLswrN}\%$
and $\magn{\SxtSetFreshLswrN}\%$ shorter on both test sets. 

A policy need not meet two rules together in training here: the single-rule
control is equivalent to the policy on all \NumWord{\SxtCtlMultiN}
combinations of two or more rules (pooled $\SxtCtlPolPoolMulti\%$
$[\SxtCtlPolPoolMultiLo,\SxtCtlPolPoolMultiHi]$; Supplementary
Table~S13). Under $N$, the control is
ahead ($\SxtCtlPolN\%$ $[\SxtCtlPolNLo,\SxtCtlPolNHi]$). Three changes to
the training, each on \NumWord{\SxtAblSeedN} training seeds, examine the parts
of PACT: a terminal-only reward, with the policy's observation unchanged, and two estimates that replace the policy's in both the
reward and the observation, one without the minimum-setup term and one, inadmissible, that charges the costliest
changeover. The terminal-only reward gives longer schedules on
every combination (pooled $\SxtAblSparsePolPoolAll\%$
$[\SxtAblSparsePolPoolAllLo,\SxtAblSparsePolPoolAllHi]$), and equivalence to
the specialists is shown on no combination, against \SxtAblPolSpecEquivOneN{} for the policy
on the same seeds. With either alternative estimate, each meeting the two endpoint
conditions of
Section~\ref{sec:family-problem}, the schedules are not distinguishable from
the policy's when pooled ($\SxtAblDzeroPolPoolAll\%$
$[\SxtAblDzeroPolPoolAllLo,\SxtAblDzeroPolPoolAllHi]$ and
$\SxtAblDmaxPolPoolAll\%$ $[\SxtAblDmaxPolPoolAllLo,\SxtAblDmaxPolPoolAllHi]$).
These results support the tested stepwise reward in this setting, whereas the
minimum-setup term and admissibility are justified here by the validity of the
planner's lower bound (Section~\ref{sec:theory-use}), not by a measured
learning benefit.

%% file: fig_cross_eval.tex
\begin{figure}[!t]
\centering
\figframe{\includegraphics[width=\linewidth]{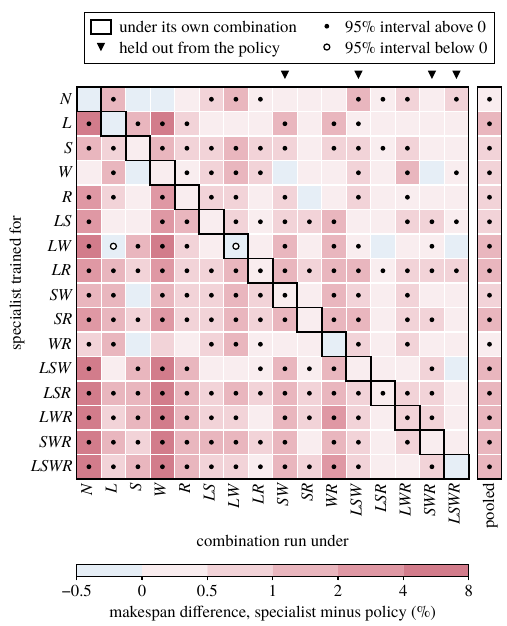}}
\caption{Mean makespan difference of each specialist from the policy under each of the
\SxtComboN{} rule combinations at the training size, in percent of the policy's makespan
(positive: the specialist's schedules are longer), over \SxtCrossSeedN{} training seeds. The last column pools each specialist over its untrained combinations.}
\label{fig:cross-eval}
\end{figure}

%% file: s7_results_q3.tex
\def\qthF#1#2{\ifcsname#1#2\endcsname\csname#1#2\endcsname\else\csname#1Prov#2\endcsname\fi}%
\makeatletter
\ifdim\dimexpr\qthF{SxtGapPol}{PoolAll}pt-\qthF{SxtGapSpec}{PoolAll}pt\relax<\EqMargin pt\else\errmessage{RQ3:pool}\fi
\ifdim\dimexpr\qthF{SxtGapSpec}{PoolAll}pt-\qthF{SxtGapPol}{PoolAll}pt\relax<\EqMargin pt\else\errmessage{RQ3:pool}\fi
\def\qth@p#1#2{\@for\qth@w:={Pol,Spec}\do{\ifdim\qthF{SxtGap\qth@w}{#1}pt>\qthF{SxtGap\qth@w}{#2}pt\else\errmessage{RQ3:lags #1}\fi}}%
\qth@p{N}{L}\qth@p{S}{LS}\qth@p{W}{LW}\qth@p{R}{LR}\qth@p{SW}{LSW}\qth@p{SR}{LSR}\qth@p{WR}{LWR}%
\ifdim\qthF{SxtGapSpec}{SWR}pt>\qthF{SxtGapSpec}{LSWR}pt\else\errmessage{RQ3:lags SWR spec}\fi
\ifdim\qthF{SxtGapPol}{SWR}pt=\qthF{SxtGapPol}{LSWR}pt\else\errmessage{RQ3:SWR policy level}\fi
\@for\qth@x:={L,LS,LW,LR,LSW,LSR,LWR,LSWR}\do{\ifnum\csname SxtBndChainAttains\qth@x\endcsname>50 \else\errmessage{RQ3:chain}\fi}%
\@for\qth@x:={N,S,W,SW}\do{\ifnum\csname SxtBndLoadAttains\qth@x\endcsname<95 \errmessage{RQ3:load}\fi}%
\@for\qth@x:={L,LR,LWR}\do{\ifdim\qthF{SxtBndLbOverBest}{\qth@x}pt<\SxtBndLbOverBestLW pt\errmessage{RQ3:bound}\fi}%
\@for\qth@x:={S,SW}\do{\ifdim\qthF{SxtBndLbOverBest}{\qth@x}pt>\SxtBndLbOverBestW pt\errmessage{RQ3:bound}\fi}%
\ifdim\SxtBndLbOverBestLW pt<95pt\errmessage{RQ3:LW}\fi\ifdim\SxtBndLbOverBestW pt<90pt\else\errmessage{RQ3:W}\fi
\makeatother
\subsection{RQ3: Distance to the Best-Known Makespan and a Lower Bound}\label{sec:res-e5}\label{sec:res-e6}
The policy's schedules lie on average \qthF{SxtGapPol}{PoolAll}\% above the
best-known makespan, and those of the specialists, each trained for one
combination, \qthF{SxtGapSpec}{PoolAll}\% (Table~\ref{tab:main-results16}),
so this distance is common to the learned schedules rather than a performance penalty attributable to policy sharing.  Adding lags to a combination shrinks this distance for the
policy and the specialists in every pair (for example, from
\qthF{SxtGapPol}{W}\% under $W$ to \qthF{SxtGapPol}{LW}\% under $LW$ for the policy),
except that the policy's distance stays level from $SWR$ to $LSWR$. Lags
likely lengthen job chains enough for them to govern the makespan instead of
the order at the stations. Consistent with this, the instance bound
(Section~\ref{sec:theory-bound}) is larger on most instances with lags, whereas
the machine-load bound is larger on almost all instances without lags or release dates.
Distances under different
combinations may also reflect unequal effort of the reference searches, whose
stopping conditions differ with and without release dates (Supplementary
Section~S5.4).

On $L$, $LW$, $LR$, and $LWR$, the mean of the larger of the two bounds over
the test instances is at least \SxtBndLbOverBestLW\% of the mean best-known
makespan, which places the mean best-known makespan within a few percent of the mean
optimum. On $S$, $W$, and $SW$, this ratio is at
most \SxtBndLbOverBestW\% and bounds the optimum only loosely, because both bounds count
only the minimum setup of each operation and ignore windows (Supplementary
Section~S3.4).

%% file: s7_results_q4.tex
\makeatletter
\def\qf@m#1{\csname#1\endcsname pt}\def\qf@lt#1#2{\ifdim\qf@m{#1}<\qf@m{#2}\else\errmessage{RQ4:#1<#2}\fi}%
\@namedef{qf@zero}{0}%
\@for\qf@x:={Twenty,TwentySeven,Thirty,Fifty,Eighty}\do{\mainWord{SxtProd\qf@x PolSpecPoolAllVOne}{non-inferior only}%
\qf@lt{SxtProd\qf@x PolSpecPoolAllHi}{qf@zero}\ifnum\csname SxtProd\qf@x RuleBehindN\endcsname=0 \else\errmessage{RQ4:behind}\fi}%
\@for\qf@x:={PolSpecPoolAll,PolRulePoolAll}\do{\qf@lt{SxtProdTwenty\qf@x}{SxtProdTen\qf@x}%
\qf@lt{SxtProdTwentySeven\qf@x}{SxtProdTwenty\qf@x}\qf@lt{SxtProdThirty\qf@x}{SxtProdTwentySeven\qf@x}%
\qf@lt{SxtProdFifty\qf@x}{SxtProdThirty\qf@x}\qf@lt{SxtProdEighty\qf@x}{SxtProdFifty\qf@x}}%
\newcount\qfN\def\qf@b{behind}%
\@for\qf@x:={DurCvTen,DurCvTwenty,DurCvThirty,DurLongDown,DurLongUp,LagHalf,LagThreeQuarters,LagFiveQuarters,LagThreeHalves,SetupHalf,SetupThreeQuarters,SetupFiveQuarters,SetupThreeHalves,SetupSameZero,SetupShell,SetupProduction,WinHalf,WinThreeHalves,WinDouble,RelHalf,RelThreeQuarters,RelFiveQuarters,Tight,MixConcrete}\do{\advance\qfN1
\mainWord{SxtSens\qf@x PolSpecAllVOne}{equivalent}\edef\qf@d{\csname SxtSens\qf@x PolRuleAllDir\endcsname}\ifx\qf@d\qf@b\errmessage{RQ4:\qf@x}\fi}%
\mainWord{SxtSensMixSteelPolSpecAllVOne}{non-inferior only}\qf@lt{SxtSensMixSteelPolSpecAllHi}{qf@zero}%
\mainWord{SxtSensMixSteelPolRuleAllDir}{ahead}\mainWord{SxtSensRelThreeHalvesPolSpecAllVOne}{equivalent}%
\mainWord{SxtSensRelThreeHalvesPolRuleAllDir}{behind}\advance\qfN2 \ifnum\qfN=26 \else\errmessage{RQ4:levels}\fi
\qf@lt{SxtSensRelHalfPolRuleAll}{SxtSensRelThreeQuartersPolRuleAll}%
\qf@lt{SxtSensRelThreeQuartersPolRuleAll}{SxtSensRelFiveQuartersPolRuleAll}%
\qf@lt{SxtSensRelFiveQuartersPolRuleAll}{SxtSensRelThreeHalvesPolRuleAll}%
\@for\qf@x:={OodAsymSetup,OodSetup,OodWindow}\do{\mainWord{Sxt\qf@x PolSpecPoolAllVOne}{equivalent}%
\mainWord{Sxt\qf@x PolRulePoolAllDir}{ahead}}%
\makeatother
\subsection{RQ4: Limits of the Policy}\label{sec:res-e4}\label{sec:res-release}
The policy remains equivalent or non-inferior to the specialists in every test
of this section (Fig.~\ref{fig:limits}), and its limits appear only against the dispatching rules: at the largest
release-date scale and, at 10 modules, on \NumWord{\SxtRuleSevenBehindN} combinations with setups.
\input{fig_limits}

From 20 to 80 modules, the policy's schedules are shorter than the
specialists' (pooled intervals below zero), and it is behind the best dispatching rule on no combination
(Fig.~\ref{fig:limits}(a); Supplementary Table~S11). Both leads
widen with batch size. At 80 modules, its schedules are
$\magn{\SxtProdEightyPolSpecPoolAll}\%$ shorter than the specialists' and
$\magn{\SxtProdEightyPolRulePoolAll}\%$ shorter than the rule's. The widening
lead over the rule is consistent with the larger share of station contention
in the makespan of larger batches (Section~\ref{sec:theory-use}).

Across the 26 levels of a sensitivity study, each changing one
parameter at the training size (Fig.~\ref{fig:limits}(b); Supplementary
Table~S14), the policy is equivalent to the specialists
except on all-steel projects, where it is non-inferior with shorter
schedules. Against the best dispatching rule, it is ahead or not
distinguishable on all levels but the release-date scale of 1.5, where the rule's schedules
are $\magn{\SxtSensRelThreeHalvesPolRuleAll}\%$ shorter, and the difference moves steadily in the rule's favor as this scale grows. Later release dates
may spread job starts, leaving less station contention for the policy to
resolve. On the changed test sets, with
asymmetric or larger setups or denser windows than in training, the policy
stays equivalent to the specialists and ahead of the rule when pooled.

%% file: fig_limits.tex
\begin{figure}[!t]
\centering
\figframe{\includegraphics[width=\linewidth]{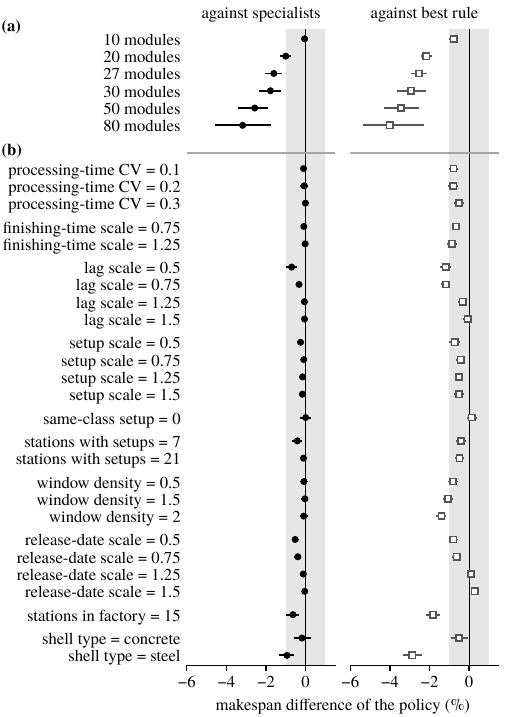}}
\caption{Pooled makespan differences of the policy from the specialists and from the
best of four dispatching rules (a) by batch size and (b) with one benchmark parameter changed at
the training size. Negative values favor the policy, lines are 95\% intervals over \NumWord{\SxtSeedN} training seeds, and the band marks the
$\pm\EqMargin\%$ margin.}
\label{fig:limits}
\end{figure}

%% file: s7_results_q5.tex
\ifnum\SxtSpecN=\SxtComboN\relax\else\errmessage{RQ5:models}\fi
\ifnum\numexpr\SxtSpecN*\SxtSpecUpdates\relax=\numexpr\SxtUpdateRatio*\SxtPolUpdates\relax\else\errmessage{RQ5:ratio}\fi
\def\latAbout#1{\ifdim\csname SxtLatPolMed#1\endcsname pt<1.25\dimexpr\csname SxtLatFourMed#1\endcsname pt\relax
  \ifdim\csname SxtLatFourMed#1\endcsname pt<1.25\dimexpr\csname SxtLatPolMed#1\endcsname pt\relax\else
  \errmessage{VI-E: the four rules take much longer than the policy at #1}\fi\else
  \errmessage{VI-E: the policy takes much longer than the four rules at #1}\fi}%
\latAbout{Ten}\latAbout{Fifty}\latAbout{Eighty}%
\subsection{RQ5: Cost of Constraint Reconfiguration}\label{sec:res-rulechange}
Within the trained rule types and parameter ranges, a rule change requires a
revised descriptor that passes the configuration checks of
Section~\ref{sec:method-checks}. The policy schedules the next batch without retraining. On one processor
core, it builds a schedule in a median of \SxtLatPolMedTen, \SxtLatPolMedFifty{}
and \SxtLatPolMedEighty\,s at 10, 50 and 80 modules, about the time that the
four dispatching rules take together (Supplementary Section~S6.3). With one specialist per combination, a combination
without a model needs a new specialist, trained for \grp{\SxtSpecUpdates}
updates and validated before its first schedule, and serving all
\SxtComboN{} combinations takes \SxtSpecN{} models with
\NumWord{\SxtUpdateRatio} times the updates of the policy. The two specialists fixed by lag status (Section~\ref{sec:res-e2}) reduce this
to two models but require knowing in advance that lags separate the
combinations.

%% file: s8_discussion.tex
\mainWord{SxtPolSpecTenInferiorOneCombos}{N}\mainWord{SxtPolSpecTenInconclOneCombos}{W}%
\ifdim\SxtPolSpecTenNLo pt>0pt\else\errmessage{VII-B: the interval under N does not lie above zero}\fi
\ifdim\SxtPolSpecTenN pt<\EqMargin pt\else\errmessage{VII-B: the mean difference under N is not below the margin}\fi
\ifdim\SxtPolSpecTenWLo pt<0pt\else\errmessage{VII-B: the interval under W does not contain zero}\fi
\ifdim\SxtPolSpecTenWHi pt>\EqMargin pt\else\errmessage{VII-B: the interval under W does not reach past the margin}\fi
\mainWord{SxtPolSpecTenWDir}{neither}%
\ifnum\SxtPolEpisodesPerCombo<\SxtSpecEpisodes\relax\else\errmessage{VII-B: the policy does not meet a combination in fewer episodes than a specialist}\fi
\ifnum\SxtCrossTopNWN<10 \errmessage{VII-B: the largest cells do not lie under N and W}\fi
\ifnum\numexpr2*\SxtCrossTopNWLagN\relax>\SxtCrossTopNWN\relax\else\errmessage{VII-B: the largest cells do not belong mostly to specialists with lags}\fi
\ifnum\SxtSpecN>\SxtTrainN\relax\else\errmessage{VII-B: a budget-sharing specialist does not meet its combination in fewer episodes than the policy}\fi
\mainWord{SxtShareNDir}{neither}%
\ifdim\SxtShareN pt<\SxtPolSpecTenN pt\else\errmessage{VII-B: the difference under N against the budget-sharing specialist is not smaller than against the specialist}\fi
\mainWord{SxtCtlTrainCombos}{N, L, S, W, R}\mainWord{SxtCtlSpecNDir}{neither}%
\ifnum\SxtCtlEpisodesPerCombo>\SxtPolEpisodesPerCombo\relax\else\errmessage{VII-B: the single-rule control does not meet N in more episodes than the policy}\fi
\mainWord{SxtSetStoredPairPoolAllVOne}{equivalent}\mainWord{SxtSetFreshPairPoolAllVOne}{equivalent}%
\mainWord{SxtPubSdTenPolSpecPoolAllVOne}{equivalent}\mainWord{SxtPubEdataPolSpecPoolAllVOne}{equivalent}%
\mainWord{SxtPubSdTwentyPolSpecPoolAllVOne}{non-inferior only}\mainWord{SxtPubBrandPolSpecPoolAllVOne}{non-inferior only}%
\mainWord{SxtPubRdataPolSpecPoolAllVOne}{non-inferior only}\mainWord{SxtPubVdataPolSpecPoolAllVOne}{non-inferior only}%
\section{Discussion}\label{sec:discussion}
\subsection{Place in the Plant's Workflow}\label{sec:disc-choice}\label{sec:disc-workflow}
At a rule change, the plant revises the descriptor and checks it with C1 to C5
and C7 (Section~\ref{sec:method-checks}); the policy then schedules the batch,
and check C6 validates the schedule before release. PACT serves plants that face several constraint combinations. A plant that
can identify in advance which rule differentiates its configurations may
instead maintain a specialist for each side of that rule. Lags play this role
on this benchmark, with the exceptions of Section~\ref{sec:res-e2}. Without such knowledge, one
policy covers every combination (Section~\ref{sec:res-rulechange}).

\subsection{Why Equivalence Is Not Shown Under $N$ and $W$}\label{sec:disc-n-w}
The two exceptions of Section~\ref{sec:res-e1} differ in kind: under $N$, the
interval lies above zero although the mean stays below the margin, whereas
under $W$, the interval is too wide to show equivalence or a difference. A
plausible explanation is training exposure: the policy meets each of its
\SxtTrainN{} training combinations in about \grp{\SxtPolEpisodesPerCombo}
episodes, against \grp{\SxtSpecEpisodes} for a specialist. The largest cross-evaluation differences occur under $N$ and $W$, mostly for
specialists trained with lags (Section~\ref{sec:res-e2}). Lags thus appear to change the
structure of good schedules most, because a lag determines which jobs compete
at a dispatch, and a network shared with lag combinations may need more
exposure to schedule well without them. Consistent with this, the
single-rule control, which meets $N$ in about \grp{\SxtCtlEpisodesPerCombo}
episodes, is not distinguishable from the specialist under $N$. The
budget-sharing specialists separate exposure from a limit of the shared
network: each meets its combination in fewer episodes than the policy, so
exposure predicts a smaller difference under $N$ against them than against the
specialists. Under $N$, the policy is not distinguishable from them
($\SxtShareN\%$ $[\SxtShareNLo,\SxtShareNHi]$), as predicted. One benchmark can support this explanation but not prove it.

\subsection{Transfer to Other Plants}\label{sec:disc-transfer}
Another plant whose rules are among the four adopts PACT by
writing them into descriptors and training a policy on its own instances, with
the same transition, mask, and estimate. The public benchmark supports this beyond the routings and shop sizes of the
case-study plant (Section~\ref{sec:res-e1}). The authors reason, without a test here,
that transport times fixed for each pair of stations, with no contention for
vehicles, meet condition~(ii) of Definition~\ref{def:family}, since the predecessor's
station is known at each dispatch, and that Proposition~\ref{thm:uniform}
extends to them without a machine-side term (Section~\ref{sec:theory-further}).  Such a new rule type needs descriptor fields, a rule channel, and code in the
environment, validator, and estimate before training.

\subsection{Limitations}\label{sec:disc-limits}
The evidence comes from one synthetic factory benchmark, with estimated
durations and generated setups, windows, and release dates due to the limited availability of plant-level data, and from public instances whose rule data follow the factory template. The
factory benchmark places its windows and release dates within the longest
job chain, so at production
batches they act on the early part of the schedule.
The policy minimizes makespan alone and schedules from an empty shop, so
due-date objectives and re-planning with work in process are untested. Without a
deployment, the declared checks C2 and C5 and the sign-off of C7 remain
untested on plant revisions. The best-known schedules come mainly from
reference searches started from the best dispatching rule, and the study compares
schedule quality, so how the methods rank under a wall-clock deadline on plant
hardware is not measured.  The sensitivity study tests one parameter at a time,
so joint shifts are untested (Fig.~\ref{fig:limits}(b)). Check C4 warns when a descriptor leaves the training ranges.

%% file: s9_conclusion.tex
\makeatletter
\ifnum\SxtPolSpecTenHeldEquivOneN=\SxtHeldN\relax\else\errmessage{VIII: not all held-out combinations are equivalent}\fi
\mainWord{SxtCtlTrainCombos}{N, L, S, W, R}%
\ifnum\SxtCtlPolMultiEquivOneN=\SxtCtlMultiN\relax\else\errmessage{VIII: the single-rule control is not equivalent on every combination of two or more rules}\fi
\mainWord{SxtSetStoredPairPoolAllVOne}{equivalent}\mainWord{SxtSetFreshPairPoolAllVOne}{equivalent}%
\ifnum\SxtAblSparsePolBehindN=\SxtComboN\relax\else\errmessage{VIII: the terminal reward does not give longer schedules on every combination}\fi
\mainWord{SxtAblSparsePolPoolAllDir}{behind}%
\def\conc@v#1{\edef\conc@a{\csname#1\endcsname}\def\conc@e{equivalent}\def\conc@n{non-inferior only}%
  \ifx\conc@a\conc@e\else\ifx\conc@a\conc@n\else\errmessage{VIII: #1 is not equivalent or non-inferior}\fi\fi}%
\@for\conc@x:={Twenty,TwentySeven,Thirty,Fifty,Eighty}\do{\conc@v{SxtProd\conc@x PolSpecPoolAllVOne}}%
\@for\conc@x:={DurCvTen,DurCvTwenty,DurCvThirty,DurLongDown,DurLongUp,LagHalf,LagThreeQuarters,LagFiveQuarters,LagThreeHalves,SetupHalf,SetupThreeQuarters,SetupFiveQuarters,SetupThreeHalves,SetupSameZero,SetupShell,SetupProduction,WinHalf,WinThreeHalves,WinDouble,RelHalf,RelThreeQuarters,RelFiveQuarters,RelThreeHalves,Tight,MixConcrete,MixSteel}\do{\conc@v{SxtSens\conc@x PolSpecAllVOne}}%
\@for\conc@x:={OodAsymSetup,OodSetup,OodWindow}\do{\conc@v{Sxt\conc@x PolSpecPoolAllVOne}}%
\mainWord{SxtSensRelThreeHalvesPolRuleAllDir}{behind}%
\mainWord{SxtRuleSevenBehindCombos}{S, SR, LSR}%
\ifdim\SxtProdEightyPolSpecPoolAll pt<0pt\else\errmessage{VIII: at 80 modules the mean difference against the specialists is not negative}\fi
\ifdim\SxtProdEightyPolSpecPoolAllHi pt<0pt\else\errmessage{VIII: at 80 modules the interval against the specialists does not lie below zero}\fi
\ifdim\SxtProdEightyPolRulePoolAll pt<0pt\else\errmessage{VIII: at 80 modules the mean difference against the rule is not negative}\fi
\ifdim\SxtProdEightyPolRulePoolAllHi pt<0pt\else\errmessage{VIII: at 80 modules the interval against the rule does not lie below zero}\fi
\@for\conc@x:={SdTen,SdTwenty,Brand,Edata,Rdata,Vdata}\do{\conc@v{SxtPub\conc@x PolSpecPoolAllVOne}}%
\makeatother
\section{Conclusion}\label{sec:conclusion}
Minimum time lags, attached setups, machine unavailability windows, and
release dates only delay the start of an operation, so one transition, one
mask, and one makespan estimate serve all \SxtComboN{} combinations. The estimate is proved exact at completion, which aligns the undiscounted
stepwise reward with the makespan, and a lower bound on every feasible
completion of a partial schedule, which gives a reference for schedule
quality. On the
simulated factory benchmark, a single policy trained on \SxtTrainN{} combinations achieves makespan equivalence to the specialists within the \EqMargin\% margin on
\SxtPolSpecTenEquivOneN{} of the \SxtComboN{}, including all
\NumWord{\SxtHeldN} held out of training, and the single-rule control, which
never meets two rules together in training, is equivalent to it on every
combination of two or more rules. A pair of specialists chosen in advance by
lag status matches the policy, and terminal-only rewards resulted in higher makespans in the evaluated setting. The policy's limits lie
where dispatching rules give shorter schedules: at the largest release-date
scale and, at the training size, on \NumWord{\SxtRuleSevenBehindN} combinations with setups. For
\PbsEightyModules-module batches, its schedules are
$\magn{\SxtProdEightyPolSpecPoolAll}\%$ shorter than the specialists' and
$\magn{\SxtProdEightyPolRulePoolAll}\%$ shorter than those of the best of four
dispatching rules, and on six public test sets, a separately trained policy is
equivalent or non-inferior to its specialists when pooled. Within the trained
rule types and parameter ranges, a plant can keep one model and handle a rule change with a revised descriptor that passes the configuration checks, whereas a new rule type needs
implementation and training. Future work can calibrate the benchmark with
plant data, add rule types, and address due dates and re-planning with work
in process.